\documentclass[runningheads]{llncs}
\usepackage[T1]{fontenc}
\usepackage{amsmath,booktabs}
\usepackage{newtxtext}
\usepackage[varvw]{newtxmath}
\usepackage{graphicx}
\usepackage{float}
\usepackage[section]{placeins}
\usepackage{flafter}
\newsavebox{\papertablebox}
\newcommand{\fitTable}[1]{%
  \sbox{\papertablebox}{#1}%
  \ifdim\wd\papertablebox>\linewidth
  \resizebox{\linewidth}{!}{\usebox{\papertablebox}}%
\else\usebox{\papertablebox}\fi}
\usepackage[hidelinks]{hyperref}
\usepackage{xcolor}

\usepackage[acronym,nonumberlist]{glossaries}
\usepackage{tikz}
\usetikzlibrary{arrows.meta,positioning,fit,calc}
\glsdisablehyper
\newacronym{eo}{EO}{electro-optical}
\newacronym{fm}{FM}{foundation model}
\newacronym{genai}{GenAI}{generative artificial intelligence}
\newacronym{gis}{GIS}{geographic information system}
\newacronym{gpu}{GPU}{graphics processing unit}
\newacronym{ml}{ML}{machine learning}
\newacronym{mtp}{MTP}{multi-task pretraining}
\newacronym{nlp}{NLP}{natural language processing}
\newacronym{rs}{RS}{remote sensing}
\newacronym{vit}{ViT}{vision transformer}
\begin{document}
\raggedbottom

\title{Pale Blue Dot on a Dime: Compute-Efficient Foundation Model Pretraining for Remote Sensing}
\titlerunning{Compute-Efficient Remote Sensing Pretraining}
\author{Charith Wickrema\inst{1}\orcidID{0009-0006-2679-4453} \and
  Eliza Mace\inst{1}\orcidID{0009-0000-0305-7449} \and
  Heidys Cabrera\inst{1}\orcidID{0009-0000-9811-8856} \and
  Shivangi Sarkar\inst{1}\orcidID{0009-0003-7281-7511} \and
  Sravya Kotamraju \inst{1}\orcidID{0009-0002-6087-6381} \and
  Eric Hughes\inst{1}\orcidID{0009-0002-1509-353X} \and
Guido Zarrella\inst{1}\orcidID{0000-0002-5770-0257}}
\authorrunning{C. Wickrema et al.}
\institute{The MITRE Corporation, McLean, VA 22102, USA\\
  \email{\{cwickrema,emace,hcabrera,ssarkar,skotamraju,hughes,jzarrella\}@mitre.org}\\
\url{https://www.mitre.org/}}

\maketitle

% !TeX root = ../main.tex
\begin{abstract}
  The rapid proliferation of Earth observation platforms has produced an unprecedented volume of unlabeled satellite imagery, creating new opportunities for self-supervised pretraining of remote sensing foundation models.
  In practice, however, training is increasingly constrained by compute rather than data availability.
  Ground sample distance and the uneven distribution of visual structure across the Earth's surface make training-content selection an important part of compute allocation.
  We present a compute-aware framework for remote sensing foundation model pretraining that combines scaling studies, dataset mixing, and interest-guided sampling to improve representation quality under constrained computational budgets.
  Our sampling approach precomputes lightweight interest sidecars for large raster scenes using GPU-based image statistics and uses offline epoch plans to prioritize structurally informative chips throughout training while remaining fully compatible with existing masked autoencoder pipelines.
  In the recorded campaign comparison, offline interest-guided pretraining reaches a validation-loss threshold of 0.15 using approximately 49\% of the reported tokens required by conventional sampling.
  At the shared reported 5,000-step checkpoint, the interest-guided campaign achieves 13.00 percentage points higher EuroSAT classification accuracy and 11.50 points higher DIOR-R detection mAP.
  Together with our scaling and dataset-mixing studies, these results inform practical training decisions under constrained compute budgets.
\end{abstract}

\glsresetall

% !TeX root = ../main.tex
\section{Introduction}
\label{sec:introduction}
Earth observation datasets offer far more unlabeled imagery than many training campaigns can process.
Self-supervised pretraining can turn this imagery into reusable representations for remote sensing, but increasing the available corpus does not remove the practical limits imposed by GPU capacity and training duration.
Under a fixed allocation, the central problem is how to distribute computation across model capacity, data sources, and the image regions presented to the model.

Satellite imagery makes this allocation problem spatial as well as computational.
Ground sample distance determines the physical extent and detail represented by a fixed-size chip.
Within a scene, smooth surfaces, repeated patterns, land-cover transitions, and built structures provide different visual signals.
Image border regions and orthorectification artifacts further reduce usable coverage.
A uniform location policy offers broad exploration, but it can devote a substantial portion of the training budget to regions with little structural variation.
The usefulness of additional imagery therefore depends on both its source and the chips selected from it.

The scale of Akupara makes exhaustive training exposure impractical.
We estimate that Akupara contains approximately $62.5$ trillion possible nonoverlapping $4\times4$ input patch tokens before masking and validity filtering.
At an empirically measured throughput of $499.5$ million input patch tokens per hour across a 15-node DGX H100 setup, processing this volume would require approximately $125{,}000$ hours, or $14.3$ years of continuous training.
This calculation assumes that every token position is visited exactly once; repeated sampling would increase the time required for exhaustive coverage.
The count describes positions across stored scenes rather than unique geographic coverage.
The estimated processing time motivates selecting useful training content from Akupara.

We study compute allocation through corpus-size and model-size scaling, dataset mixing, and offline interest-guided chip selection, evaluating reconstruction alongside downstream classification, detection, and segmentation.
Source probabilities allocate exposure among imagery collections, while reusable structural scores and offline epoch plans determine which chips are presented within scenes.
The motivating campaign allocates 120 H100 GPUs for 30 days, requiring choices about capacity, sources, and spatial content within a fixed training duration.

The experiments show why campaign decisions require both reconstruction diagnostics and downstream evaluation.
Corpus expansion improves classification and detection under the fixed-epoch protocol, while segmentation responses range from substantial gains to nearly flat or nonmonotonic changes.
Larger models achieve lower reconstruction error without producing a consistent downstream ranking.
Dataset mixing and interest-guided sampling likewise produce task-specific transfer outcomes.
We use these observations to inform practical campaign choices, with the experimental comparisons reported in Section~\ref{sec:results} and their implications discussed in Section~\ref{sec:discussion}.

\subsubsection{Contributions}
\begin{enumerate}
  \item Corpus- and model-size scaling measurements with explicit exposure budgets, seed coverage, and downstream evaluations for campaign planning.
  \item A matched source-mixture comparison separating configured exposure, structural-content summaries, and task-specific transfer.
  \item Reusable structural scoring and offline epoch plans for chip selection, with downstream comparisons and measured preprocessing costs under explicit exposure protocols.
\end{enumerate}

% !TeX root = ../main.tex
\section{Related work}
\label{sec:related-work}

\subsection{Masked pretraining for remote sensing}
Masked autoencoders (MAEs) learn visual representations by reconstructing missing image content with an asymmetric encoder--decoder architecture~\cite{mae}.
Remote sensing adaptations incorporate information about how satellite imagery is acquired.
SatMAE introduces temporal embeddings and spectral band grouping for temporal and multispectral observations~\cite{satmae}.
Scale-MAE incorporates ground sample distance into positional encoding and reconstructs low- and high-frequency image content to learn representations across spatial scales~\cite{scalemae}.
These approaches demonstrate the value of adapting masked pretraining to geospatial imagery.
Our work retains the Scale-MAE objective and investigates how model capacity, data-source allocation, and within-scene selection affect the representations learned within a training budget.

\subsection{Compute-aware scaling and data allocation}
The effectiveness of large-scale pretraining depends on the allocation of computation between model capacity and training exposure.
Compute-optimal language-model studies examine this allocation jointly~\cite{chinchilla}, while vision-transformer scaling studies characterize relationships among model size, data, and compute in image recognition~\cite{scalingvit}.
Data selection further influences the return on training exposure: pruning can improve performance relative to random subsets~\cite{datapruning}, and filtering preferences can change with the available training budget as repeated exposure to selected examples competes with access to additional data~\cite{datafiltering}.

These findings motivate evaluating capacity, dataset size, and selection policy together when planning remote sensing pretraining.
We use scaling studies and downstream evaluations to inform feasible training configurations and source mixtures.
Language-model token ratios serve as planning heuristics; the observed geospatial experiments do not establish a compute-optimal allocation law.
Our focus is on identifying useful configurations under explicit exposure rules and hardware constraints.

\subsection{Geospatial dataset construction and chip selection}
Geospatial pretraining requires choices about both training dataset composition and the locations sampled within each scene.
SSL4EO-S12 and SSL4EO-L provide geographically distributed datasets spanning multiple seasons and sensor products~\cite{ssl4eos12,ssl4eol}, with SSL4EO-L also rejecting nodata-contaminated samples.
CACo combines change-aware contrastive learning with geographic sampling that avoids ocean locations and favors areas near urban centers~\cite{caco}.
These approaches show that geographic coverage and sample construction influence the training distribution before representation learning begins.

Akupara-1M was assembled to increase diversity in sensor collection metadata while emphasizing coverage around major population centers to obtain visually informative content.
Our earlier study additionally describes population-weighted, attribute-balanced sampling of working subsets~\cite{akupara}.
Such scene-level selection does not ensure informative content throughout each scene: large areas of smooth water or other low-variation surfaces can remain.
Scene selection and within-scene chip selection therefore address complementary aspects of the training distribution.

The inherited geospatial pretraining toolkit (GPTK)~\cite{scalemae} supports an optional content-biased sampler that draws two candidate chips from a scene, computes their pixel-value standard deviations as a proxy for visual entropy, and retains the candidate with the larger value.
Standard deviation measures intensity dispersion rather than entropy directly.
We extend this two-candidate heuristic through reusable, multiscale structural features, explicit coverage checks, and scheduled selection across a grid of eligible chips.
Source weights allocate exposure among datasets, while these within-scene policies determine which content receives that exposure.

DINOv3 provides a related example of changing the spatial information presented over training~\cite{dinov3}.
Its main pretraining stage uses $256\times256$ inputs, followed by high-resolution adaptation with larger global crops.
Our offline planner instead retains a fixed chip size while progressively narrowing the candidate pool toward chips with higher structural scores.
This schedule is analogous in its increasing emphasis on spatial detail, although structural interest and input resolution are distinct controls and higher interest does not directly measure feature scale.

\subsection{Structural guidance and sampling curricula}
Structural image features can guide several stages of masked pretraining.
FG-MAE uses histograms of oriented gradients and normalized difference indices as reconstruction targets~\cite{fgmae}.
SelectiveMAE uses gradient-histogram scores and progressive token selection to reduce the content encoded and reconstructed within satellite images~\cite{selectivemae}.
Our approach applies structural guidance before masked pretraining by selecting whole chips from large scenes.
It preserves the reconstruction objective while changing which image regions receive training exposure.

Curriculum learning additionally changes the presentation of examples over time~\cite{curriculum}.
Rege Cambrin et al. investigate remote sensing curricula based on geographic isolation and compression-based visual complexity, using time-dependent sample-loss weights in contrastive and MAE pretraining~\cite{geographicisolation}.
Our offline method narrows a ranked candidate pool across planned epochs and stores the selected chip locations before training.
It changes sample presentation without requiring model-dependent difficulty estimates or per-epoch selection inside training workers.
Gradient-based importance sampling instead targets stochastic-gradient variance~\cite{importancesampling}; our sampler uses no inverse-probability loss correction and consequently changes the training distribution.

The methodological gap addressed here is reusable whole-chip selection with explicit validity checks and reproducible plans for large-scene imagery.
Structural variation remains a heuristic whose downstream value must be measured under stated exposure budgets and comparison limits.

% !TeX root = ../main.tex
\section{Pretraining datasets}
\label{sec:pretraining-datasets}
Throughout this paper, a \emph{scene} denotes a full source satellite image, and a \emph{chip} denotes the spatial sample supplied as one example in a training batch.
Pretraining chips are $448\times448$ pixels; transformer patches are the smaller units tokenized within each chip.

\begin{figure}[htbp]
  \centering
  \includegraphics[width=\linewidth]{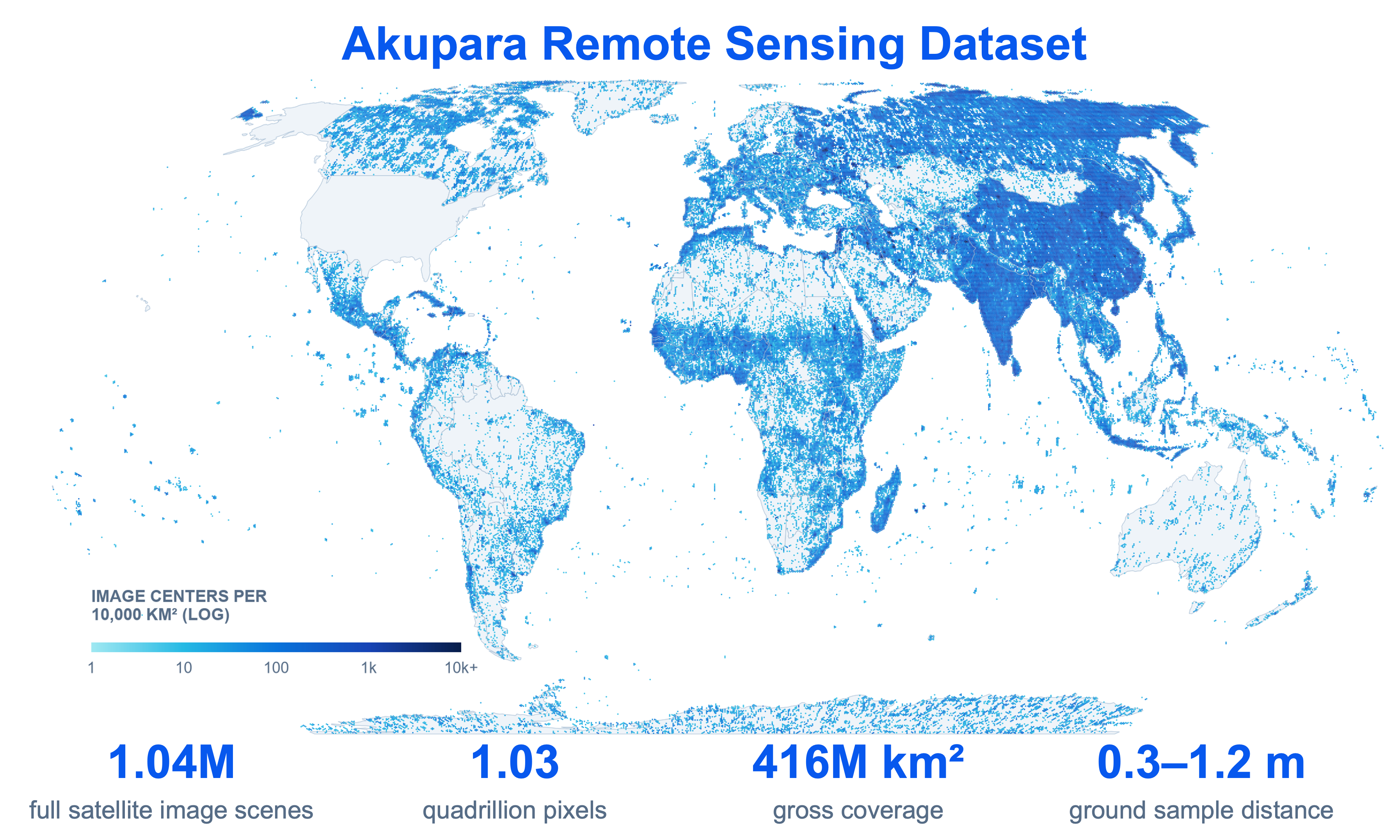}
  \caption{Geographic distribution of the published Akupara dataset~\cite{akupara}.
  Color indicates scene-center density per 10,000\,km$^2$ on a logarithmic scale.
  The summary statistics describe the published dataset. The experiments report sampled-chip counts and training exposure separately.}
  \label{fig:akupara_overview}
  \Description{World map of Akupara scene-center density with a logarithmic color scale and dataset-wide scene, pixel, gross-coverage, and ground-sample-distance summaries.}
\end{figure}

Akupara~\cite{akupara} provides the principal source of large-scene imagery in the planning study.
The full dataset (Akupara-1M) contains approximately one million globally distributed WorldView-3 scenes with panchromatic and eight-band multispectral products, occupying approximately one petabyte.
Akupara-100k is a subset used for pilot experiments.
The corpus-size study also uses 10k, 50k, and 250k subsets.
These names count source scenes, whereas the model consumes sampled chips.
Figure~\ref{fig:akupara_overview} summarizes Akupara's geographic distribution.
Epoch conventions and scene- and chip-reuse rules depend on the study and are defined in Section~\ref{sec:methods}; training comparisons also report optimizer updates and token exposure.

The PlanetEU and PlanetNK datasets provide repeated PlanetScope observations over sites in Ukraine and North Korea, respectively.
fMoW~\cite{fmow}, xView~\cite{xview}, and RarePlanes~\cite{rareplanes} contribute imagery centered on more curated areas or objects.
The source inventory is summarized in Table~\ref{tab:datasets}.
The modalities listed in the table describe available products rather than the channels actually supplied to every model.
The fMoW test partition is excluded from pretraining, following the partition policy in the companion evaluation paper~\cite{evaluationframework}.

\begin{table*}[t]
  \centering
  \caption{Available pretraining source inventories, rather than per-experiment training manifests or scored-chip counts.
  Full-scene imagery is substantially larger than chip-based datasets and serves as the primary source of pretraining data.}
  \label{tab:datasets}
  \small
  \setlength{\tabcolsep}{3pt}
  \begin{tabular*}{\linewidth}{@{\extracolsep{\fill}}p{0.16\linewidth}p{0.20\linewidth}p{0.13\linewidth}p{0.14\linewidth}p{0.27\linewidth}@{}}
    \toprule
    Dataset & \raggedright Modality & \raggedright Storage size & \raggedright Images & \raggedright Description \tabularnewline
    \midrule
    Akupara-1M & \raggedright PAN + 8-band MSI & \raggedright $\sim$1 PB & \raggedright 1M scenes & \raggedright Global WV-3 orthorectified imagery \tabularnewline
    \addlinespace[2pt]
    Akupara-100k & \raggedright PAN + 8-band MSI & \raggedright $\sim$100 TB & \raggedright 100k scenes & \raggedright Sampled subset of Akupara-1M \tabularnewline
    \addlinespace[2pt]
    PlanetEU & \raggedright PlanetScope MSI & \raggedright $\sim$8 TB & \raggedright 7,691 scenes & \raggedright Ukraine time series \tabularnewline
    \addlinespace[2pt]
    PlanetNK & \raggedright PlanetScope MSI & \raggedright $\sim$37 TB & \raggedright 36,853 scenes & \raggedright North Korea time series \tabularnewline
    \addlinespace[2pt]
    fMoW-Full & \raggedright PAN/MSI & \raggedright $\sim$3.5 TB & \raggedright 363k chips & \raggedright Global areas of interest \tabularnewline
    \addlinespace[2pt]
    fMoW-RGB & \raggedright RGB & \raggedright $\sim$200 GB & \raggedright 363k chips & \raggedright RGB version of fMoW \tabularnewline
    \addlinespace[2pt]
    RarePlanes & \raggedright PAN/MSI & \raggedright $\sim$30 GB & \raggedright 187 scenes & \raggedright Curated aircraft imagery \tabularnewline
    \addlinespace[2pt]
    xView & \raggedright RGB/MSI & \raggedright $\sim$18 GB & \raggedright 846 scenes & \raggedright Curated object-centric imagery \tabularnewline
    \bottomrule
  \end{tabular*}
\end{table*}

% !TeX root = ../main.tex
\section{Methods}
\label{sec:methods}
The following protocols specify training exposure, source allocation, and offline chip selection, followed by downstream evaluation and reporting conventions.
Structural scores are computed once and reused across epoch plans that fix chip locations before training while retaining the reconstruction objective.
Preprocessing, planning, training, and evaluation are separate components of resource cost.

All studies use Scale-MAE pretraining~\cite{scalemae}.
Epoch counts follow the study-specific conventions below.
Equal epoch counts across scene inventories do not imply equal chip or token exposure, and equal update counts across model configurations do not imply equal compute.
We therefore track optimizer updates, token exposure, and checkpoint identities alongside epochs.

For the standalone Akupara scaling and interest-guided sampling studies, an \emph{epoch} denotes a nominal pass through the configured scene inventory, with one chip selected from each scene.
It does not denote exhaustive exposure to all chips or pixels within those scenes.
Successive passes can select different chips, and offline chip-selection histories permit repetition after the applicable candidate pool is exhausted.
For dataset-mixing campaigns, an epoch instead denotes a configured block of mixed-source draws: smaller sources can repeat, whereas Akupara scenes are sampled without replacement across the campaign.
This restriction on scene reuse is distinct from the within-scene chip-selection history.
We retain epoch counts as scheduling labels and report optimizer updates and token exposure when comparing training budgets.

\subsection{Scaling studies}
\label{sec:scaling-method}
Scaling studies compare model capacity and corpus availability under feasible training configurations.
We first identify per-GPU batch limits and starting optimization settings.
Model-size experiments then examine how loss and transfer change when larger models receive proportionally larger token budgets~\cite{chinchilla}.

\subsubsection{Corpus-size protocol}
The corpus-size study trains ViT-B for five epochs on Akupara subsets of 10k, 50k, 100k, 250k, and approximately 1M scenes, using seeds 42, 43, 67, 68, and 69.
Larger subsets therefore receive both broader scene exposure and more optimization updates.
We report means and sample standard deviations across the five pretraining seeds; this protocol does not isolate corpus diversity at fixed compute.

\subsubsection{Model-size protocol}
The model-size study compares ViT-B, ViT-L, ViT-H, and ViT-G under an allocation of approximately 20 input patch tokens per nominal model parameter.
We empirically tested the maximum per-GPU batch size that fit in memory under our pretraining configuration, obtaining 40, 32, 16, and eight chips for ViT-B, ViT-L, ViT-H, and ViT-G, respectively.
The feasibility pilots used Akupara-25k for 20 epochs.
These are setup-specific feasibility measurements rather than universal limits for the architectures.
Table~\ref{tab:model_configs} lists the tested batch limits and intended token allocations.

Larger backbones require more GPU memory for model and training state, leaving less capacity for batched activations.
With GPU count and gradient accumulation fixed, the smaller per-device batch also reduces the effective update batch.
Gradient accumulation can restore the effective batch but requires additional forward and backward passes per optimizer update.
Larger models also require more computation per chip.
They therefore combine a larger target token budget with a greater processing cost per token; batch-size limits alone do not quantify the resulting throughput penalty.
These constraints inform the choice of ViT-L for the longer campaign, balancing capacity against the memory and processing demands of ViT-H and ViT-G.

\begin{table}[htbp]
  \centering
  \caption{Model configurations and empirically tested per-GPU batch limits for our pretraining setup.
  Intended training budgets allocate approximately 20 input patch tokens per nominal model parameter.
  Batch limits depend on the model, training configuration, and available GPU memory.}
  \label{tab:model_configs}
  \begin{tabular}{lrrr}
    \toprule
    Model & Parameters & Max.\ batch per GPU & Input patch tokens \\
    \midrule
    ViT-B & 86M  & 40 & 1.72B \\
    ViT-L & 303M & 32 & 6.00B \\
    ViT-H & 630M & 16 & 12.6B \\
    ViT-G & 1.8B &  8 & 36.0B \\
    \bottomrule
  \end{tabular}
\end{table}

\subsection{Dataset mixing}
\label{sec:mixing-method}
Dataset mixing controls the fraction of training draws allocated to each imagery source.
The configured source weights specify these fractions across the mixed training stream, rather than the fraction of each source's inventory used.
Smaller datasets are oversampled as needed to supply their allocated share, so their source images can appear repeatedly.
Akupara instead supplies a subset of scenes sampled without replacement across the entire dataset-mixing campaign.
Its allocated number of scene draws must therefore remain within the available scene inventory.
After a source image is selected, the configured chip-selection policy determines the spatial content presented to the model.

The focused experiment compares three equal-weight mixtures using ViT-B and pretraining seed 42.
The first combines Akupara and PlanetEU; the second adds xView and RarePlanes; the third additionally includes fMoW-Full.
Each source receives an equal share within its mixture, so adding a source reduces the shares assigned to the existing sources.
All three runs use 5,000 optimizer updates with matching logged batch, gradient-accumulation, and periodic learning-rate settings.
We compare their representations on common downstream tasks because changing the source mixture also changes the source-specific validation population.
Reconstruction losses are therefore interpreted within each mixture rather than used as a common ranking across mixtures.

Additional source pilots and hand-weighted mixtures use different training budgets and are reported separately in Appendix~\ref{app:mixing-details}.
The Heavy, Base, and Light allocations are separate ViT-L campaign candidates that vary Akupara's share while retaining temporal and curated imagery.
The proposed longer campaign combines a selected allocation with interest-guided sampling of Akupara chips.

\subsection{Interest-guided sampling}
\label{sec:interest-method}
Interest-guided sampling uses precomputed structural scores to determine which chips within a source image receive training exposure.
We separate chip eligibility from structural preference so that unusable coverage can be excluded independently of the interest score.

We initially designed the sidecars to support online planning at the start of each training epoch.
Candidate curricula changed the sampling probabilities over time to place increasing emphasis on structurally interesting chips.
In practice, maintaining chip-selection histories for sampling without replacement imposed substantial memory requirements, while generating each new plan introduced delays at epoch boundaries.
These costs made online planning impractical for the intended long campaign.
We therefore use offline planning exclusively in the proposed training setup, generating the curriculum's chip selections before pretraining begins.
The sidecars remain reusable across alternative curricula, while training workers load the saved selections rather than recomputing them.

\subsubsection{Image preparation and usable coverage}
\label{sec:source-normalization-validity}
Akupara imagery is prepared following our earlier corpus study~\cite{akupara}.
We extract nonoverlapping $448 \times 448$ candidate chips on a regular grid, retaining only chips fully contained within each raster.
Images smaller than the chip size are excluded from grid-based extraction but retained for native-image diagnostics.
Per-band radiometric scaling follows Eq.~\eqref{eq:source_scaling} in Appendix~\ref{app:source-scaling}.

\begin{figure}[htbp]
  \centering
  \includegraphics[width=\linewidth]{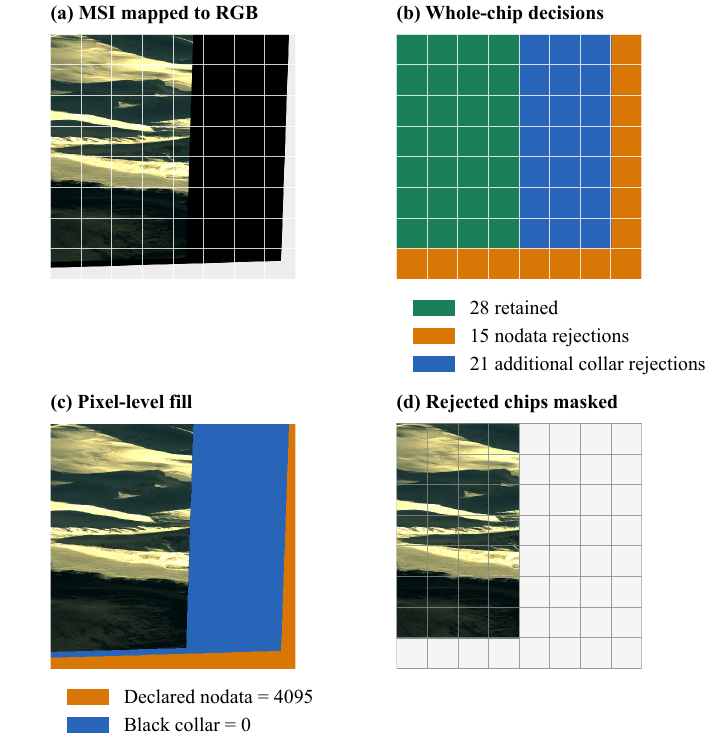}
  \caption{Whole-chip exclusion in an orthorectified eight-band MSI crop, spectrally subsampled to RGB.
  (a) Nonoverlapping $448\times448$-pixel chips.
  (b) Sequential chip decisions.
  (c) Declared nodata (4095, orange) and border-connected black fill (zero, blue).
  (d) Rejected chips masked in full.
  The nodata-coverage screen rejects 15 of 64 chips; zero-collar filtering removes 21 additional chips (14 entirely black and seven mixed), leaving 28 eligible chips.
  RGB uses a common display stretch excluding both fill values; masks use native pixel values.}
  \label{fig:chip_eligibility}
\end{figure}

Usable coverage is determined from geometric support, nodata regions, reprojection gaps, and boundary-connected black or white fill.
Border collars are identified using eight-neighbor connectivity, avoiding the exclusion of isolated dark or bright objects.
Unrecognized black collars introduce artificial image-to-fill boundaries that can inflate gradient and Laplacian responses.
A score-weighted planner could then favor boundary chips containing substantial blank fill, allocating input tokens to padding rather than observed imagery; collar-coverage exclusion prevents this preference from being mistaken for useful structural content.
Base-valid chips require at least 95\% source-valid pixels, with nodata and reprojection-gap fractions each at most 5\%.
Figure~\ref{fig:chip_eligibility} summarizes the chip eligibility process.

\subsubsection{Local structural features}
\label{sec:structural-interest-features}

We compute four complementary features to characterize local image structure for interest-based sampling: (1) local intensity variation, (2) gradient magnitude, (3) Laplacian magnitude, and (4) band disagreement.

The features describe texture, first- and second-order boundaries, and variation across selected bands.
Texture and gradient channels use local neighborhoods of widths $w\in\{15,31,63\}$ pixels; Laplacian magnitude and band disagreement use width 15.
These neighborhoods are defined in pixels rather than physical distance.
Appendix~\ref{app:structural-feature-definitions} defines the feature maps, invalid-pixel filling, numerical stabilization, filter boundaries, and tiled support.

\subsubsection{Pooling and score fusion}
\label{sec:pooling-fusion}

The four structural feature families yield eight channels, including a diagnostic 63-pixel gradient channel with zero fusion weight.
Let $F_{ik}(p)$ denote the dense response of channel $k$ for image $i$.
Table~\ref{tab:feature_fusion} in Appendix~\ref{app:feature-normalization} gives the channel-specific normalization scales and fusion weights.
Each channel is spatially averaged over candidate chip $g$ of image $i$ and normalized using a fixed amplitude scale:
\begin{equation}
  R_{ik}(g)=\frac{1}{s^2}
  \sum_{p\in\Omega_i(g)}F_{ik}(p),
  \qquad
  N_{ik}(g)=\operatorname{clip}\!\left(
    \frac{R_{ik}(g)}{a_k},0,1
  \right),
  \label{eq:feature_pooling}
\end{equation}
Here, $s=448$ is the candidate chip side length, and $\Omega_i(g)$ contains its $s^2$ pixels.
This chip-level pooling region is distinct from the local feature neighborhood of width $w$ used to construct each feature map.
The constant $a_k>0$ is the channel-specific normalization scale.

\begin{figure}[htbp]
  \centering
  \includegraphics[width=\linewidth]{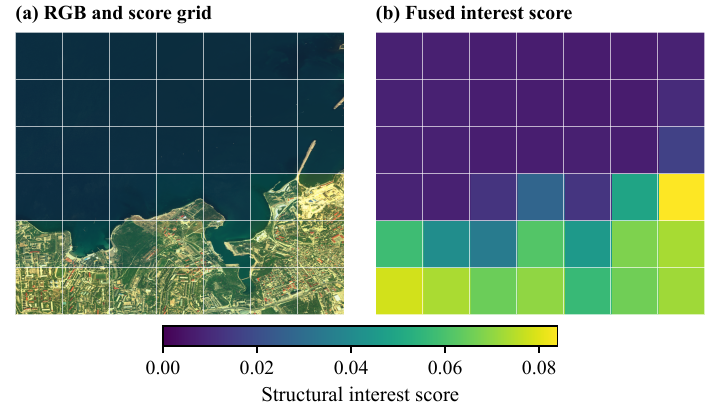}
  \caption{Structural interest scores for a four-band MSI scene acquired on 5 May 2021 (Akupara gid 489021), spectrally subsampled to RGB.
    The crop contains a $6\times7$ grid of nonoverlapping $448\times448$-pixel chips.
    Panel (a) shows the RGB image and chip grid, and panel (b) shows the fused chip scores.
    Scores use absolute feature normalization and the configured fusion weights; a common RGB contrast stretch is used only for display.
  Built-up coastal chips receive higher scores than smooth-water chips in this illustrative crop.}
  \label{fig:interest_overlay}
\end{figure}

The final interest score is the weighted sum of normalized responses:
\begin{equation}
  S_i(g)=
  \begin{cases}
    \displaystyle\sum_{k=1}^{8}\alpha_kN_{ik}(g),
    & \text{if base-valid},\\
    0, & \text{otherwise},
  \end{cases}
  \label{eq:fused_score}
\end{equation}
where $\alpha_k\geq0$ and $\sum_k\alpha_k=1$.
The resulting score measures structural variation rather than semantic importance.
Figure~\ref{fig:interest_overlay} illustrates the fused scores for an MSI crop containing urban coastline and relatively smooth water.
Appendix~\ref{app:interest-examples} documents the dense feature responses and lowest- and highest-scoring chips for this example.

\subsubsection{Interest map precomputation and storage}
\label{sec:sidecar-generation}
We precompute and store interest maps as reusable sidecar files containing candidate locations, pooled features, fused scores, and coverage fractions.
These files enable efficient loading, statistical analysis, and sampling without recomputing image features.

The sidecar representation also supports incremental extension: additional feature or coverage channels can be appended without regenerating existing structural features.
After the initial generation run, we identified border-connected black collars that were distinct from the nodata borders introduced by orthorectification.
We added collar-coverage fields to the existing sidecars and recomputed chip eligibility before generating the offline plans.
This update reused the previously computed structural scores while allowing the planner to reject chips containing the newly identified fill.
Here, additional channels refer to sidecar fields, not additional spectral bands supplied to the model.

Sidecar construction details are provided in Appendix~\ref{app:interest-generation}, planning and training details in Appendix~\ref{app:interest-planning}, and resource measurements in Appendix~\ref{app:interest-efficiency}.

\subsubsection{Offline epoch planning}
\label{sec:offline-preplanning}
We select training chips before pretraining and store a shuffled target list for each planned epoch.
This separates reusable scene scoring from distributed image loading and avoids maintaining chip-selection history in training workers.
Each accepted source image contributes one selected chip per planned epoch; source images without an eligible chip are excluded.
The plan row count defines the nominal epoch length.
For Akupara, these source images are full scenes.

For each image, eligible finite-score chips are ranked by decreasing stored score.
A rank cutoff defines the candidate prefix used at each epoch.
The default schedule for a plan of $E$ epochs decreases linearly from rank $E$ to rank one over $E-1$ intervals.
A single-epoch plan uses rank one.
The narrowing prefix increases selectivity over the planned campaign.

We also implemented a probabilistic option for chip selection, where previously selected chips are removed before a score-weighted draw.
For eligible candidate $g$ of image $i$ at epoch $e$, selection uses
\begin{equation}
  p_e(g\mid i)=
  \frac{\max\{\widehat S_i(g),0\}+\epsilon_s}
  {\sum_{h\in\mathcal A_{i,e}}(\max\{\widehat S_i(h),0\}+\epsilon_s)},
  \qquad \epsilon_s=10^{-4},
  \label{eq:offline_probability}
\end{equation}
where $\widehat S_i$ is the stored fused score and $\mathcal A_{i,e}$ is the nonempty available prefix.
A zero-score pool therefore gives uniform selection within that pool.
If no unused candidate remains, the reset policy clears that image's used-chip history before drawing again.
The selected chip is marked used, and a separate deterministic shuffle determines the epoch's target order.
Repetition across resets is permitted; without-replacement draws do not establish unique geographic coverage over the entire campaign.
Appendix~\ref{app:interest-planning} gives the plan settings and resume behavior.

\subsubsection{Training integration and evaluation protocol}
\label{sec:training-integration}
Training loads the current epoch's saved plan and extracts each selected chip in the coordinate frame and at the dimensions used for scoring.
Translation and scale augmentation can be disabled to preserve the selected spatial target; flipping, normalization, and model masking remain separate operations.
The chip then passes through the existing Scale-MAE pipeline without changing the reconstruction objective.

The extended comparison reports training and transfer trajectories and a descriptive first crossing of validation loss 0.15.
Appendix~\ref{app:interest-comparison} documents the comparison protocol, token conversion, and training configurations.

Diagnostics distinguish eligible source chips, planned selections, and chips actually delivered during training.
Source mixing, distributed assignment, and repeated draws can make delivered exposure differ from the saved plan inventory.
Coverage and repetition measurements therefore require both a fixed source inventory and the relevant selection records.
Appendix~\ref{app:interest-diagnostics} describes the coverage limits.

\subsection{Downstream evaluation and reporting}
\label{sec:downstream-evaluation}
The detailed protocols follow in Appendix~\ref{app:downstream-evaluation}.
Separate image-content interest diagnostics for the datasets used in these comparisons appear in Appendix~\ref{app:downstream-interest-distributions}; they do not add model-performance endpoints to these cohorts.

Checkpoint evaluation follows the companion framework~\cite{evaluationframework}.
The pretrained backbone remains frozen during classification, segmentation-decoder training, and detector adaptation.
Classification uses GEO-Bench~\cite{geobench} adaptations of EuroSAT, PV4GER, ForestNet, and BrickKiln with similarity-weighted $k$-nearest-neighbor voting.
The classification comparisons report top-1 accuracy at $k=200$.

A Dense Prediction Transformer (DPT) decoder~\cite{dpt} measures segmentation transfer using validation mIoU.
For detection, we use a rotated implementation of Faster R-CNN~\cite{fasterrcnn} evaluated on DIOR-R~\cite{diorr}.
Both adaptation procedures fit task-specific components without updating the pretrained encoder.

Pretraining uses $448\times448$ chips with $4\times4$ patches.
Classification and segmentation use $224\times224$ inputs, while detection images fit within $448\times448$ pixels with aspect ratio preserved.
Benchmark reconstruction and held-out pretraining validation loss provide complementary diagnostics rather than additional transfer tasks.

% !TeX root = ../main.tex
\section{Results}
\label{sec:results}
The practical value of a training choice depends on the features it produces within the available allocation.
We therefore interpret reconstruction loss alongside downstream performance, first for scaling, then for source allocation and within-scene selection.
The main figures retain the comparisons that inform the longer campaign; detailed sweeps and additional tasks appear in the corresponding appendices.

\subsection{Scaling studies: exposure, capacity, and transfer}
\label{sec:scaling-results}
\subsubsection{Corpus-size scaling}
Increasing the corpus under the five-epoch protocol improves reconstruction loss and classification performance (Figure~\ref{fig:scaling_payoff}), consistent with the data-scaling trend reported in our earlier Akupara study~\cite{akupara}.
Across five pretraining seeds, mean EuroSAT accuracy rises from $39.38\pm1.15\%$ with 10,000 scenes to $66.43\pm0.80\%$ with approximately one million scenes.
The 27.04-percentage-point improvement, computed from unrounded values, is statistically significant in a two-sided paired $t$-test across matching seeds ($t(4)=46.87$, $p<10^{-5}$).
The other three classification tasks also improve, with task-dependent gains (Figure~\ref{fig:scaling_classification}(a)); the complete endpoint summary appears in Appendix~\ref{app:scaling-details}.

Detection provides additional evidence of improved transfer with corpus expansion (Figure~\ref{fig:scaling_payoff}(e)).
DIOR-R reported AP50 increases monotonically across the five corpus sizes, from 14.89\% with 10,000 scenes to 35.41\% with approximately one million scenes.
This corresponds to a gain of 20.52 percentage points.

Segmentation shows stronger task dependence (Figure~\ref{fig:scaling_segmentation}(a)).
PV4GER validation mIoU increases monotonically from 43.43\% to 91.96\%, a gain of 48.53 percentage points.
NeonTree remains nearly unchanged, at 53.52\% and 53.97\% for the smallest and largest corpora, while cashew plantation peaks at 35.12\% with 50,000 scenes rather than the largest corpus.
Corpus expansion therefore produces substantial gains on some dense tasks without yielding a uniform segmentation response.
Larger corpora also receive more optimization updates under the fixed-epoch protocol, so these results do not separate corpus diversity from additional training exposure.

The complementary diagnostic in Appendix~\ref{app:interest-sampling-variability} shows decreasing variability of mean interest under independent chip draws, while its expected value remains fixed.
This reference calculation is distinct from pretraining-seed variation and does not reproduce the scene-selection procedure used for the corpus-size study.

\subsubsection{Model-size scaling}
Model-size scaling differs from the nearly flat loss response reported under the fixed training budget in our earlier Akupara study~\cite{akupara}.
Here, training exposure increases with capacity, allocating approximately 20 input patch tokens per nominal model parameter using a Chinchilla-inspired planning heuristic~\cite{chinchilla}.
Endpoint validation loss declines from 3.5991 for ViT-B to 0.6162 for ViT-G, with a descriptive log--log fit of $R^2=0.939$.

Classification transfer does not consistently follow this loss ordering.
EuroSAT accuracy increases from 36.70\% for ViT-B to 44.09\% for ViT-G, while BrickKiln decreases from 82.28\% to 78.18\%.
The full classification comparison appears in Figure~\ref{fig:scaling_classification} in Appendix~\ref{app:scaling-details}.

\begin{figure}[p]
  \centering
  \includegraphics[width=\linewidth]{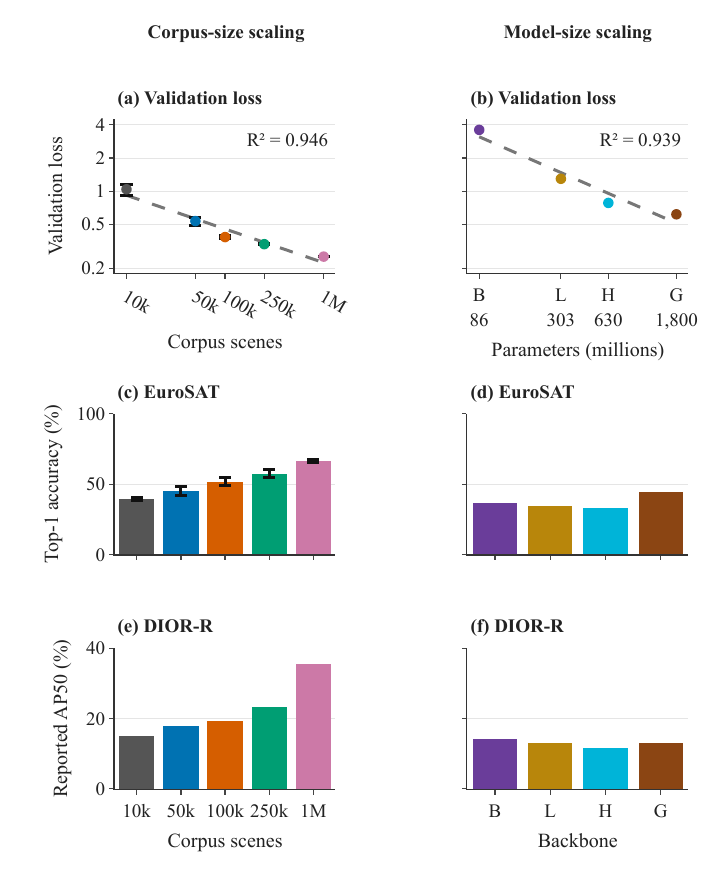}
  \caption{Corpus-size scaling (left) and model-size scaling on the 1M corpus (right).
    Panels (a,b): log--log validation-loss fits ($R^2=0.946$ and $0.939$); (c,d): EuroSAT $k=200$ top-1 accuracy; (e,f): reported DIOR-R AP50.
  Corpus loss and classification show means and sample SD over five pretraining seeds; model and detection results use seed 42.}
  \label{fig:scaling_payoff}
\end{figure}

Detection and segmentation likewise provide no single backbone ranking (Figures~\ref{fig:scaling_payoff}(f) and~\ref{fig:scaling_segmentation}(b)).
DIOR-R reported AP50 is highest for ViT-B at 14.10\%, compared with 12.90\% for ViT-G.
Across the six segmentation tasks, each tested backbone leads at least one endpoint; the complete values and task-specific rankings appear in Appendix~\ref{app:scaling-details}.
Some differences are small, and these single-seed rankings do not establish statistically reliable architectural advantages.

The benchmark reconstruction diagnostics in Appendix~\ref{app:scaling-details} further illustrate this mismatch between reconstruction quality and downstream transfer (Figure~\ref{fig:scaling_reconstruction}).

\FloatBarrier
\subsection{Dataset mixing: task-specific transfer}
\label{sec:mixing-results}
\subsubsection{Structural interest across source datasets}
\begin{figure}[!htbp]
  \centering
  \includegraphics[width=\linewidth]{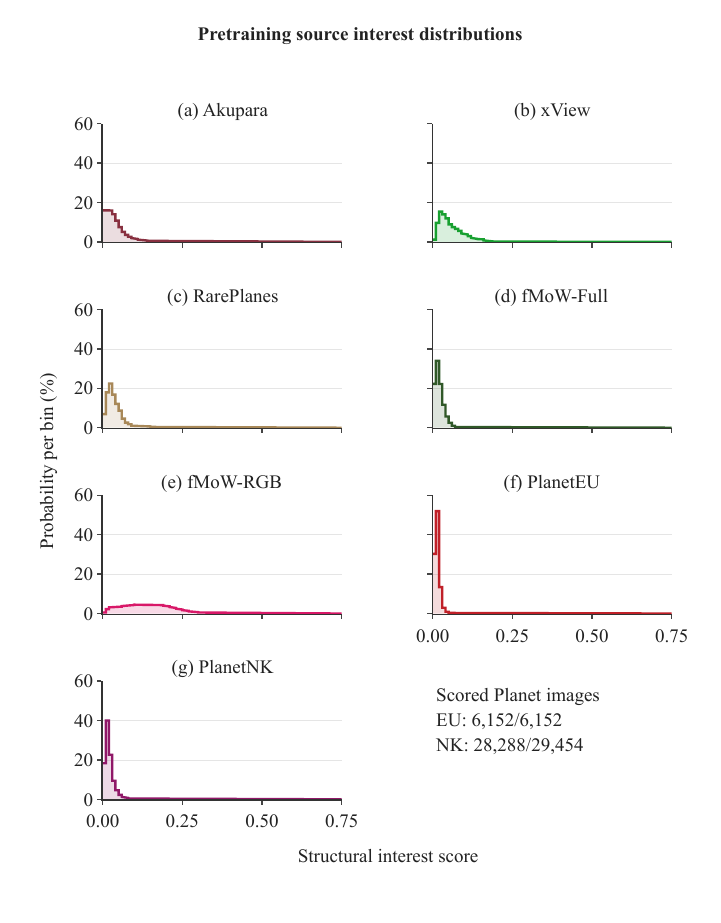}
  \caption{
    Structural interest distributions from base-valid $448$-pixel stored chips, without an additional strict-collar filter.
    Panels share score and probability axes, with common 0.01-wide bins over 0--0.75; each source sums independently to 100\%.
    PlanetNK statistics use the available scored sample.
    The fMoW-RGB export combines RGB/MSRGB presentations rather than independent acquisitions.
  These inventory distributions are separate from delivered training draws; scoring cohorts are summarized in Appendix~\ref{app:source-score-inventory}.}
  \label{fig:source_interest_distributions}
\end{figure}

We first characterize the structural content available from each source using the interest scores defined in Section~\ref{sec:interest-method}.
Figure~\ref{fig:source_interest_distributions} compares the available score distributions for Akupara, xView, RarePlanes, fMoW-Full, fMoW-RGB, PlanetEU, and PlanetNK.
The histograms pool base-valid stored chips without an additional strict-collar filter and normalize each source independently.
They describe the scored chip inventory rather than the distribution delivered by the image and chip sampler.
The fMoW-RGB export includes RGB and MSRGB presentations, which are not independent acquisitions.
Per-source scoring and radiometric metadata are retained with the distribution summaries.

The audited Akupara stored-chip distribution has mean interest 0.03965 and median 0.03128.
The corresponding curated-source means are 0.05875 for xView, 0.03904 for RarePlanes, 0.02113 for fMoW-Full, and 0.14024 for the combined fMoW-RGB export.
PlanetEU has mean 0.01444, and the available-sample mean for PlanetNK is 0.02127.
These distributions characterize structural variation under the specified scoring procedure; a higher score alone does not establish greater semantic or geographic diversity.
Section~\ref{sec:mixing-discussion} discusses the roles of curation, resolution, and source diversity in interpreting these scores.

\subsubsection{Predicted interest under configured source allocations}
To summarize each configured allocation using the measured source inventories, we define the nominal source-weighted score
\begin{equation}
  \overline{S}_{m}=\sum_{d}p_{m,d}\mu_d,
  \label{eq:mixture_interest_summary}
\end{equation}
where $p_{m,d}$ is source $d$'s configured draw probability in mixture $m$ and $\mu_d$ is the pooled base-valid stored-chip mean for that source, using the same inventory and filtering convention as Figure~\ref{fig:source_interest_distributions}.
Each stored chip contributes equally within its source; histogram-based estimates weight score bins by their recorded chip counts.
The two-, four-, and five-source exploratory mixtures have nominal weighted scores of 0.02705, 0.03797, and 0.03460, respectively.
Adding xView and RarePlanes raises the nominal mean from the two-source to the four-source allocation, whereas adding fMoW-Full lowers it in the five-source allocation.
Appendix~\ref{app:mixture-interest} reports the separate candidate and historical allocation summaries.

\subsubsection{Observed classification transfer across source allocations}
The focused comparison evaluates three equal-weight mixtures under a shared 5,000-update protocol.
The two-source mixture contains Akupara and PlanetEU; the four-source mixture additionally includes xView and RarePlanes; the five-source mixture also includes fMoW-Full.
Adding a source renormalizes all source probabilities, so each comparison changes both source composition and the exposure allocated to existing sources.

EuroSAT $k=200$ accuracy is 65.98\%, 64.98\%, and 58.70\% for the two-, four-, and five-source mixtures, respectively.
The five-source allocation therefore scores 7.28 percentage points below the two-source allocation.
ForestNet shows a different response, with accuracies of 33.97\%, 33.77\%, and 37.82\%, corresponding to a 3.84-percentage-point increase between the two- and five-source mixtures.
PV4GER accuracy remains similar at 86.69\%, 86.99\%, and 86.69\%.
BrickKiln accuracy is 87.89\%, 87.49\%, and 86.49\%, a decrease of 1.40 percentage points between the two- and five-source mixtures.
These results demonstrate task-specific responses to source allocation rather than a uniform advantage from adding datasets.

The comparison distinguishes structural content from downstream utility: an allocation can favor one task while reducing performance on another.
Because each mixture also changes its source-specific validation population, reconstruction loss is not used as a common ranking across mixtures.
All three conditions use one pretraining seed, so the reported differences do not quantify between-seed uncertainty.
Broader source screens and hand-weighted allocations are provided in Appendix~\ref{app:mixing-details}.

\begin{figure}[!htbp]
  \centering
  \includegraphics[width=\textwidth]{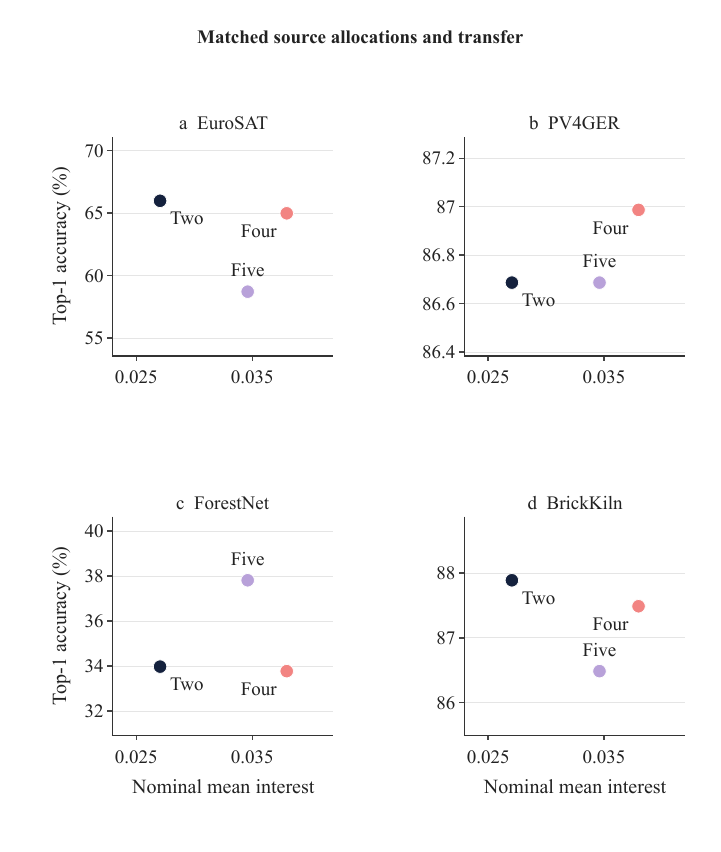}
  \caption{Existing $k=200$ classification endpoints versus nominal mean source interest for the matched ViT-B, seed-42 mixture cohort.
    Two sources combine Akupara and PlanetEU equally; Four sources add xView and RarePlanes at 25\% each; Five sources add fMoW-Full at 20\% each.
  All use 5,000 optimizer updates, batch 40, accumulation three, one node, and learning-rate period 100.}
  \label{fig:mixture_interest_transfer}
\end{figure}

\subsubsection{Structural interest and classification transfer}
The score--transfer comparison in Figure~\ref{fig:mixture_interest_transfer} does not show a common task-performance ordering by nominal mean interest.
The four-source allocation has the highest nominal score, but EuroSAT and BrickKiln favor two sources, ForestNet favors five sources, and PV4GER varies little across the three allocations.

\FloatBarrier
\subsection{Interest-guided sampling: reconstruction and transfer}
\label{sec:interest-results}
\begin{figure}[p]
  \centering
  \includegraphics[width=\linewidth]{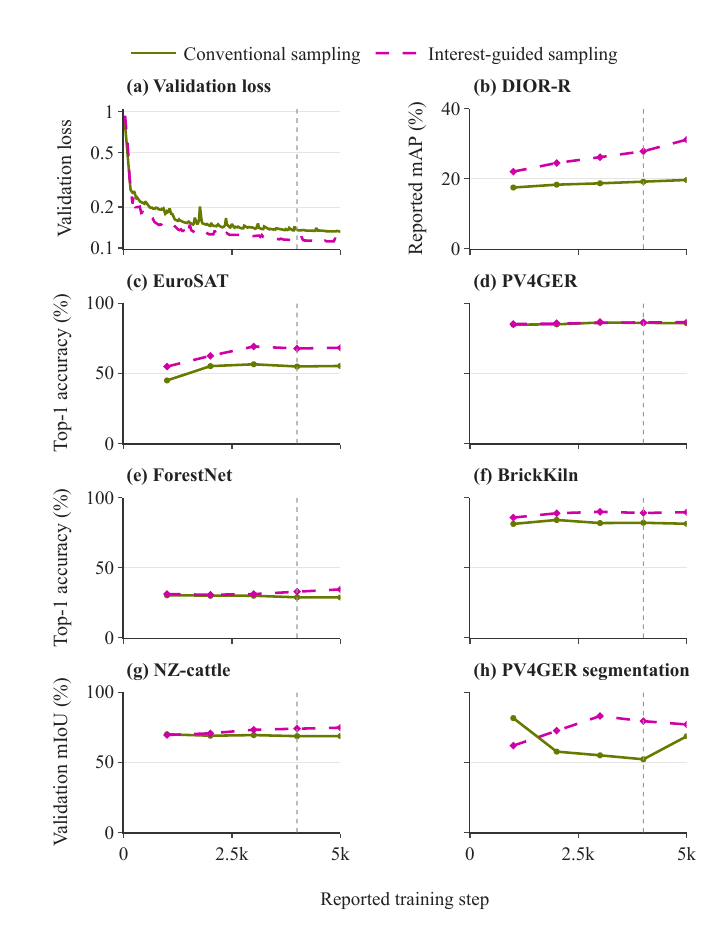}
  \caption{Conventional sampling and interest-guided sampling in extended ViT-B campaigns, one pretraining seed each.
    Shown are (a) validation loss, (b) reported DIOR-R mAP, (c--f) frozen-feature $k=200$ classification, and (g,h) DPT validation mIoU.
  Dotted lines mark coordinate 4,000 (nominally 200 epochs); downstream checkpoints extend to 5,000 (250 epochs).}
  \label{fig:interest_campaign_payoff}
\end{figure}

The validation loss first falls below 0.15 at parent log step 779 with offline interest-guided plans and step 1,599 with conventional sampling (Figure~\ref{fig:interest_campaign_payoff}(a)).
Under the common conversion of 60.216 million tokens per step, these coordinates correspond to 46.9 and 96.3 billion tokens, respectively: a 51\% reduction in reported token exposure to the first observed threshold crossing.
It is a reconstruction-loss comparison, not a downstream-performance equivalence or measured GPU-hour saving.

At the 5,000-step checkpoint, interest-guided sampling produces different transfer gains across the seven downstream tasks (Figure~\ref{fig:interest_campaign_payoff}).
EuroSAT $k=200$ accuracy reaches 68.22\%, compared with 55.22\% for conventional sampling, a gain of 13.00 percentage points.
PV4GER classification accuracy reaches 86.39\% and 85.69\%, respectively, a gain of 0.70 percentage points.
ForestNet accuracy reaches 34.58\% with interest-guided sampling and 28.82\% with conventional sampling, a gain of 5.76 percentage points.
BrickKiln accuracy reaches 89.59\% and 81.38\%, respectively, a gain of 8.21 percentage points.
All four classification tasks favor the interest-guided campaign at this checkpoint, with gains ranging from 0.70 to 13.00 percentage points.
Appendix~\ref{app:interest-transfer-scores} (Figure~\ref{fig:interest_transfer_accuracy}) compares these fixed accuracy pairs against native-resolution and standardized 224-pixel validation interest scores.
Native-resolution interest distributions for all 11 downstream datasets appear in Appendix~\ref{app:downstream-interest-distributions}, Figures~\ref{fig:downstream_interest_native_classification_detection} and~\ref{fig:downstream_interest_native_segmentation}.

DIOR-R detection mAP reaches 31.16\% with interest-guided sampling, compared with 19.66\% for conventional sampling, a gain of 11.50 points.
NZ-cattle validation mIoU reaches 74.68\% and 68.70\%, respectively, a gain of 5.98 percentage points.
PV4GER segmentation validation mIoU reaches 76.96\% and 68.56\%, respectively, a gain of 8.40 percentage points.
These endpoint differences show that the observed transfer advantages extend to detection and segmentation.

The trajectories provide additional context for these endpoint comparisons.
DIOR-R mAP continues to increase over the recorded interest-guided interval, while PV4GER segmentation fluctuates substantially, so its endpoint advantage should be interpreted alongside the full trajectory.

% !TeX root = ../main.tex
\section{Discussion}
\label{sec:discussion}
\subsection{Interpreting the scaling results}
The scaling studies distinguish improvements associated with broader training exposure from the task-specific returns to additional model capacity.
Under the fixed-epoch protocol, corpus expansion improves all four classification endpoints and produces a monotonic increase in DIOR-R reported AP50.
Its segmentation benefits are less uniform: PV4GER improves strongly, NeonTree remains nearly unchanged, and several other tasks respond nonmonotonically.
The practical value of additional imagery therefore depends on the downstream task rather than on corpus size alone.
Because larger corpora also receive more optimization updates, these experiments do not isolate diversity at fixed compute.

The independent-chip reference in Appendix~\ref{app:interest-sampling-variability} helps distinguish sample quantity from average structural content.
Across 10,000 to one million draws, the central 95\% sampling interval for mean interest narrows approximately tenfold while the expected mean remains unchanged (Figure~\ref{fig:corpus_interest_variability}).
This concentration follows from repeatedly sampling the same empirical score distribution; it does not demonstrate that larger scene corpora contain more or less diverse information.
Corpora with similar mean interest can differ in score distributions, semantic coverage, acquisition conditions, and geographic or temporal redundancy.
Because the pooled-chip simulation omits scene-level dependence and the actual stratified corpus-selection procedure, it cannot quantify variation between the evaluated scene subsets or attribute their transfer gains to diversity.
The corpus-size gains remain compatible with broader task-relevant coverage and additional optimization exposure, whose contributions require scene-level analyses and comparisons at fixed compute to separate.

Model-size scaling presents a different pattern.
Increasing token exposure with capacity restores a clear reconstruction-loss trend, and ViT-G has the lowest benchmark reconstruction error on all four evaluated image populations.
Detection and segmentation nevertheless yield different backbone rankings, including the highest observed detection score for ViT-B.
Lower reconstruction error is therefore insufficient for choosing a backbone, even when larger models receive proportionally larger token budgets.
The single-seed dense-task comparisons establish descriptive differences rather than statistically reliable architectural rankings.

One possible explanation is that useful content diversity remains limiting as model capacity increases.
The model-size study holds the scene inventory and sampling policy fixed rather than jointly expanding the corpus, introducing source mixtures, or applying interest-guided selection.
Additional tokens need not provide proportionally more varied or task-relevant content.
This interpretation remains a hypothesis: objective alignment, optimization, checkpoint maturity, and adaptation variability may also contribute.
Joint experiments that vary capacity, exposure, and content selection are needed to distinguish these explanations.

\subsection{Dataset mixing, structural interest, and source diversity}
\label{sec:mixing-discussion}
Structural interest characterizes local image variation under the selected features and preprocessing.
Dataset diversity also concerns the range and dependence of semantic, geographic, temporal, and acquisition conditions, while downstream utility is measured by performance on a specified task.
A source can contribute useful coverage without having a high mean structural score, and two sources with similar score distributions can contain complementary information.

The source distributions in Figure~\ref{fig:source_interest_distributions} support a source-specific interpretation of curation: fMoW-RGB has higher mean interest than Akupara, whereas fMoW-Full has a lower mean.
The elevated fMoW-RGB scores are consistent with human-curated chips centered on annotated functional regions~\cite{fmow}, while chips sampled from large scenes can include extensive low-variation regions.
Curation alone therefore does not identify a uniformly higher-interest source.
The lower observed Planet scores are also consistent with PlanetScope's coarser resolution relative to WorldView multispectral and panchromatic imagery, while repeated observations can still contribute temporal coverage.
The fixed-pixel feature neighborhoods also cover different physical extents across sensors.

The matched two-, four-, and five-source allocations have nominal means of 0.02705, 0.03797, and 0.03460.
Adding xView and RarePlanes raises the mean, whereas adding fMoW-Full lowers it; source count and mean interest therefore need not increase together.
The four-source allocation nevertheless does not consistently yield the strongest transfer: EuroSAT and BrickKiln favor two sources, ForestNet favors five, and PV4GER changes little (Figure~\ref{fig:mixture_interest_transfer}).
With three conditions per task and one pretraining seed per condition, these observations do not establish a causal or generally predictive relationship between interest and transfer.
They support evaluating source allocations against the intended task portfolio rather than maximizing a single structural-score summary.

The allocation summaries in Appendix~\ref{app:mixture-interest} describe intended source exposure, not the chips actually delivered after image selection, oversampling, and within-scene planning.
Likewise, the Heavy/Base/Light score ordering does not establish a diversity ranking or a downstream-performance winner.
These distinctions allow complementary sources to remain useful campaign candidates while leaving their final allocation to matched transfer and exposure measurements.

\subsection{Interest-guided sampling and task dependence}
\label{sec:interest-discussion}
Structural selection changes the allocation of visual content presented during pretraining.
Favoring boundaries, local variation, and spectral disagreement is a plausible mechanism when conventional sampling frequently encounters smooth regions, but our comparisons do not isolate individual feature contributions.
The differing classification, detection, and segmentation trajectories also argue against selecting training duration from reconstruction alone.

The offline-plan comparison in Section~\ref{sec:interest-results} reaches validation loss below 0.15 with 51\% fewer reported tokens in the recorded campaign pair.
The result is a first observed reconstruction-loss threshold crossing; it does not imply comparable downstream performance or a proportional GPU-hour reduction.
Task-specific targets and matched evaluation are required for either stronger claim.

The complete validation inventories in Appendix~\ref{app:content-diagnostics} do not support a monotonic relationship between benchmark mean interest and the gain from interest-guided pretraining.
PV4GER and BrickKiln have similar native mean scores (0.13645 and 0.13716), yet their classification gains are 0.70 and 8.21 percentage points; EuroSAT has a lower native mean (0.07931) and the largest observed gain (13.00 points).
The absolute accuracies in Figure~\ref{fig:interest_transfer_accuracy} also reflect task difficulty and accuracy ceilings; an association with those accuracies would not establish a larger sampling benefit.
Score ordering is sensitive to preprocessing: resizing to 224 pixels reverses the mean-interest ordering of EuroSAT and ForestNet.

\subsection{Campaign design under a limited compute budget}
\label{sec:selected-campaign}
The motivating allocation of 120 H100 GPUs for 30 days limits both feasible model size and delivered training exposure.
The scaling studies, dataset-mixing experiments, and interest-guided sampling comparison inform complementary choices for this allocation.
The proposed setup combines a ViT-L backbone, the Base source probabilities in Table~\ref{tab:final_mixes}, and interest-guided Akupara sampling using offline score-weighted plans.

ViT-L accommodates a per-device batch of 32 in the tested configuration, compared with 16 for ViT-H and eight for ViT-G, while providing more capacity than ViT-B.
These feasibility measurements and the task-specific transfer results inform the capacity choice; neither the token-per-parameter heuristic nor a short validation-loss ranking establishes an optimum over the full allocation.
The matched mixture experiments show task-dependent trade-offs without a single allocation leading across all four classification tasks.
We therefore selected Base as a practical campaign allocation, retaining 60\% Akupara while assigning the remaining exposure to temporal and curated imagery.
This choice balances the evaluated source-allocation trade-offs; it does not establish that Base is optimal or that all alternative allocations are equivalent.
Its source probabilities specify intended draw proportions rather than guaranteed delivered proportions or unique geographic coverage.

Offline planning makes the selected chip locations reproducible before training and avoids maintaining selection histories or generating plans inside the training loop.
The reconstruction and downstream observations in Section~\ref{sec:interest-results} motivate this choice.
The studies evaluate individual planning choices rather than the combined configuration over the full 30-day allocation.

The empirically measured throughput in Section~\ref{sec:introduction} is configuration-specific and should not be assumed to hold across different backbone sizes, source mixtures, or loading configurations.
Reusing unchanged sidecars can amortize feature-generation costs, but the workload-specific measurements in Table~\ref{tab:akupara-subset-cost} do not include every campaign component.
These preparation measurements do not constitute an end-to-end campaign-cost comparison (Appendix~\ref{app:interest-efficiency}).
The selected configuration therefore remains a practical campaign design rather than a demonstrated compute-optimal allocation.

\subsection{Limitations and scope}
The coupled changes in corpus diversity and exposure, and in capacity and token budget, limit causal interpretations of the scaling results.
The descriptive dense-task rankings require replication before being treated as reliable model preferences.

Structural variation is a heuristic: texture and sensor noise can receive high scores, while smooth land covers can be important for downstream tasks.
Fixed pixel chips span different physical areas at different GSDs.
These effects motivate testing sensor scaling, source weights, and scene-selection rules rather than treating the score as semantic utility.
Validity and structural selection require separate baselines for attribution.

% !TeX root = ../main.tex
\section{Conclusion}
We examine scaling studies, dataset mixing, and interest-guided sampling as complementary tools for compute-constrained remote sensing pretraining.
Corpus expansion improves classification and detection under the fixed-epoch protocol, while segmentation responses depend strongly on the task.
Increasing model capacity with proportionally larger token budgets improves reconstruction loss without yielding a consistent downstream ranking.
These findings support evaluating model capacity and training content against the intended task portfolio rather than selecting configurations from reconstruction loss alone.

The recorded interest-guided campaign reaches the stated validation-loss threshold with 51\% fewer tokens and shows transfer advantages across classification, detection, and segmentation.
Reusable sidecars and offline planning provide a practical mechanism for controlling chip selection, while the preprocessing measurements quantify preparation costs for the evaluated workloads.
Replicated comparisons and complete campaign resource accounting are needed to establish the net efficiency of the proposed longer training setup.

% !TeX root = ../main.tex
\begin{credits}
  \subsubsection{\ackname}
  This work was supported by the MITRE Independent Research and Development Program.

  \subsubsection{\discintname}
  The authors have no competing interests to declare that are relevant to the content of this article.
\end{credits}

\begin{center}
  \textbf{\textcopyright 2026 The MITRE Corporation}
\end{center}

{\raggedright \textbf{Approved for Public Release; Distribution Unlimited. Public Release Case Number 26-2609.}\par}

\bibliographystyle{splncs04}
\bibliography{references}

\appendix
\renewcommand*{\theHsection}{appendix.\arabic{section}}
% !TeX root = ../main.tex
% Supporting material follows the main scaling -> mixing -> interest order.
\section{Scaling study details}
\label{app:scaling-details}
The following protocols and per-seed measurements supplement the scaling studies in Sections~\ref{sec:scaling-method} and \ref{sec:scaling-results}.

\subsection{Additional optimization details}
The corpus-size protocol in Section~\ref{sec:scaling-method} uses a gradient-accumulation factor of one.
The model-size runs use a WSD schedule over the full run, whereas the throughput pilots use cyclic WSD.
The model-size runs use capacity-dependent token budgets.

\subsection{Backbone and optimization}
\label{app:backbone-settings}
The study uses a Scale-MAE-based pretraining pipeline~\cite{scalemae} with ViT-B, ViT-L, ViT-H, and ViT-G backbones.
Parameter counts and empirically measured per-GPU batch limits appear in Table~\ref{tab:model_configs}.
The feasibility pilots used Akupara-25k for 20 epochs; their batch limits are specific to the tested setup.
The recorded settings use AdamW with learning rate $10^{-4}$ and weight decay $10^{-4}$.
These settings are selected for the experiments based on findings from our earlier study~\cite{akupara}.

Pretraining uses three-channel $448\times448$-pixel chips and $4\times4$-pixel ViT patches, giving 12,544 patch positions before masking.
The masking ratio is 0.75.
RGB inputs are min--max normalized in the training pipeline; pretraining and downstream resizing are distinct operations.
The companion evaluation paper documents the shared ViTScaleMAE setup and task-specific adaptation protocols~\cite{evaluationframework}.
The main model and corpus cohorts retain their stated exposure budgets and seed coverage.
Pretraining uses the Scale-MAE reconstruction objective. During downstream evaluation, we freeze the encoder and adapt only the task-specific components.

\subsection{Corpus-size measurements and inference}
Tables~\ref{tab:data_scaling_small} and~\ref{tab:data_scaling_large} combine the per-seed measurements by corpus size.
Values are rounded only for display from the verified final-checkpoint exports.
The shared five-epoch protocol processes 50,000, 250,000, 500,000, 1,250,000, and 5,000,000 chips per seed for 10k, 50k, 100k, 250k, and 1M, respectively.
For the EuroSAT endpoint comparison between Akupara-10k and Akupara-1M, we apply a two-sided paired $t$-test to the five within-seed accuracy differences, using unrounded values.
Each pair shares a pretraining seed and the evaluation protocol.
The inference applies to the 10k-to-1M comparison for these fixed subsets across the five pretraining seeds.
\begin{table}[htbp]
  \centering\small
  \setlength{\tabcolsep}{4pt}
  \caption{Per-seed five-epoch ViT-B results on Akupara-10k, Akupara-50k, and Akupara-100k.
  EuroSAT accuracy uses $k=200$; reconstruction is the EuroSAT masked-L1 diagnostic.
  Accuracy is reported to two decimal places and L1 to four; means and sample SD are in Table~\ref{tab:data_scaling_summary}.}
  \label{tab:data_scaling_small}
  \begin{tabular}{lrrrrrr}
    \toprule
    Seed & \multicolumn{2}{c}{Akupara-10k} & \multicolumn{2}{c}{Akupara-50k} & \multicolumn{2}{c}{Akupara-100k} \\
    & Accuracy (\%) & L1 & Accuracy (\%) & L1 & Accuracy (\%) & L1 \\
    \midrule
    42 & 38.02 & 0.0794 & 42.46 & 0.0608 & 48.22 & 0.0617 \\
    43 & 38.81 & 0.0877 & 41.87 & 0.0601 & 55.13 & 0.0545 \\
    67 & 40.28 & 0.0648 & 49.78 & 0.0533 & 49.35 & 0.0529 \\
    68 & 38.96 & 0.0790 & 47.78 & 0.0555 & 52.56 & 0.0459 \\
    69 & 40.83 & 0.0702 & 43.96 & 0.0616 & 53.22 & 0.0411 \\
    \bottomrule
  \end{tabular}
\end{table}

\begin{table}[htbp]
  \centering\small
  \setlength{\tabcolsep}{4pt}
  \caption{Per-seed five-epoch ViT-B results on Akupara-250k and Akupara-1M.
  EuroSAT accuracy uses $k=200$; reconstruction is the EuroSAT masked-L1 diagnostic.
  Accuracy is reported to two decimal places and L1 to four; means and sample SD are in Table~\ref{tab:data_scaling_summary}.}
  \label{tab:data_scaling_large}
  \begin{tabular}{lrrrr}
    \toprule
    Seed & \multicolumn{2}{c}{Akupara-250k} & \multicolumn{2}{c}{Akupara-1M} \\
    & Accuracy (\%) & L1 & Accuracy (\%) & L1 \\
    \midrule
    42 & 57.07 & 0.0292 & 66.24 & 0.0126 \\
    43 & 58.41 & 0.0272 & 65.87 & 0.0112 \\
    67 & 58.52 & 0.0277 & 65.50 & 0.0147 \\
    68 & 52.59 & 0.0290 & 67.26 & 0.0131 \\
    69 & 60.81 & 0.0307 & 67.26 & 0.0140 \\
    \bottomrule
  \end{tabular}
\end{table}

Table~\ref{tab:data_scaling_summary} summarizes training exposure and five-seed EuroSAT classification and reconstruction endpoints for the corpus-size study.
\begin{table}[t]
  \centering
  \caption{Five-epoch ViT-B corpus-size study.
  Mean $\pm$ sample standard deviation over five seeds.
  Training exposure increases with corpus size.}
  \label{tab:data_scaling_summary}
  \small
  \fitTable{%
    \begin{tabular}{lrrr}
      \toprule
      Corpus & Input tokens (B) & kNN (\%) $\uparrow$ & Recon L1 $\downarrow$ \\
      \midrule
      Akupara-10k & 0.627 & $39.38 \pm 1.15$ & $0.0762 \pm 0.0089$ \\
      Akupara-50k & 3.14 & $45.17 \pm 3.45$ & $0.0583 \pm 0.0036$ \\
      Akupara-100k & 6.27 & $51.70 \pm 2.85$ & $0.0512 \pm 0.0080$ \\
      Akupara-250k & 15.7 & $57.48 \pm 3.05$ & $0.0288 \pm 0.0014$ \\
      Akupara-1M & 62.7 & $66.43 \pm 0.80$ & $0.0131 \pm 0.0014$ \\
      \bottomrule
  \end{tabular}}
\end{table}

\FloatBarrier

\subsection{Sampling variability of mean structural interest}
\label{app:interest-sampling-variability}
This supplementary analysis separates finite-sample variation in mean structural interest from variation across pretraining seeds.
We sample with replacement from the measured Akupara base-valid pooled stored-chip score distribution, weighting each stored score value by its recorded chip count and applying no additional strict-collar filter.
The empirical distribution contains 4,265,874,281 chip scores and has mean $\mu=0.03964955$.
For each nominal size $n\in\{10{,}000,50{,}000,100{,}000,250{,}000,1{,}000{,}000\}$, an exact multinomial draw of score counts yields the mean of $n$ independent chips without materializing individual draws.
The independent-chip draw counts match the nominal scene counts in the corpus-size study.

\begin{figure}[p]
  \centering
  \includegraphics[width=\linewidth]{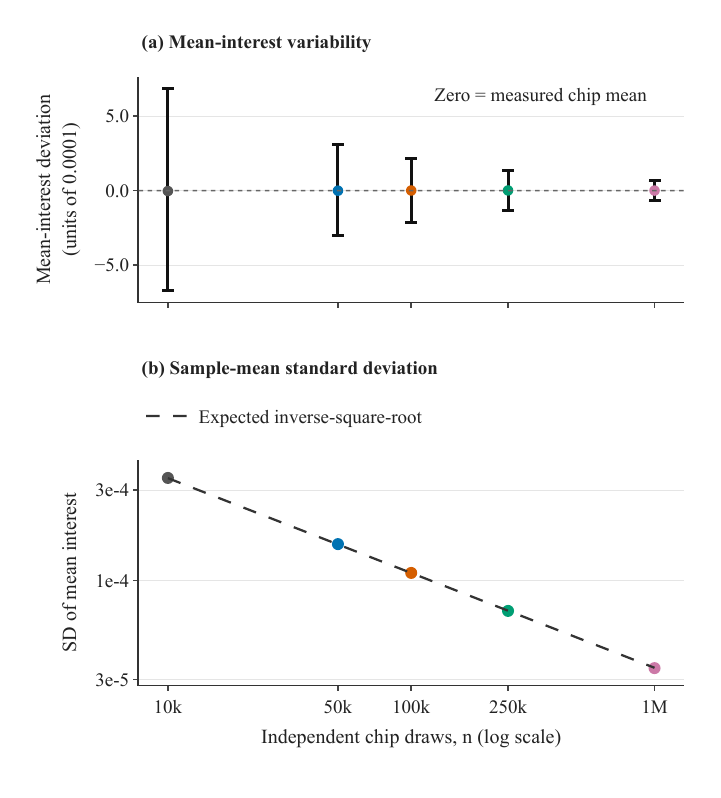}
  \caption{Monte Carlo variability of mean structural interest under independent-chip sampling.
    Each draw size uses 50,000 primary-seed trials sampled with replacement from the measured Akupara base-valid pooled stored-chip distribution.
    Panel (a) shows the trial median and central 95\% sampling interval as deviations from the pooled-chip mean. The dotted line denotes zero deviation.
    Panel (b) compares simulated standard deviations with the analytical $\sigma/\sqrt{n}$ reference derived from the measured chip-score variance.
  Colors follow the corpus-size palette.}
  \label{fig:corpus_interest_variability}
\end{figure}

We run 50,000 trials per size for each of two independent random seeds using size-specific NumPy PCG64 streams.
Figure~\ref{fig:corpus_interest_variability} reports the primary seed; the second seed provides a separate numerical check and is not pooled with it.
Central 95\% sampling intervals use the 2.5th and 97.5th percentiles with linear interpolation, and simulated standard deviations use the sample estimator.
At 50,000 trials, all interval widths changed by less than 1\% relative to the retained 25,000-trial prefixes and differed by less than 1.5\% between seeds.
We also compare the simulated means and standard deviations with their analytical values.

Increasing draw count reduces variability without raising expected mean interest (Figure~\ref{fig:corpus_interest_variability}(a)).
The central 95\% interval width narrows from $1.36\times10^{-3}$ at 10,000 draws to $1.35\times10^{-4}$ at one million draws, approximately a tenfold reduction.
The simulated standard deviation decreases from $3.47\times10^{-4}$ to $3.45\times10^{-5}$ and agrees with the independent-draw prediction $\sigma/\sqrt{n}$ to within 0.51\% across both seeds and all five sizes (Figure~\ref{fig:corpus_interest_variability}(b)).
The analytical reference uses the population standard deviation of the measured score distribution for $\sigma$.

The intervals describe repeated-sample variability under independent chip draws rather than uncertainty about the pooled-chip mean.
The pooled distribution does not reproduce scene-level dependence, repeated acquisitions, or the stratified scene-selection procedure used to construct the actual corpora.
Assessing semantic diversity, geographic representativeness, or generalization across subsets requires an analysis at the scene or corpus level. Explaining the downstream scaling gains also requires linking corpus properties to transfer.

\FloatBarrier

\subsection{Supplementary transfer and reconstruction results}
\begin{figure}[p]
  \centering
  \includegraphics[width=\linewidth]{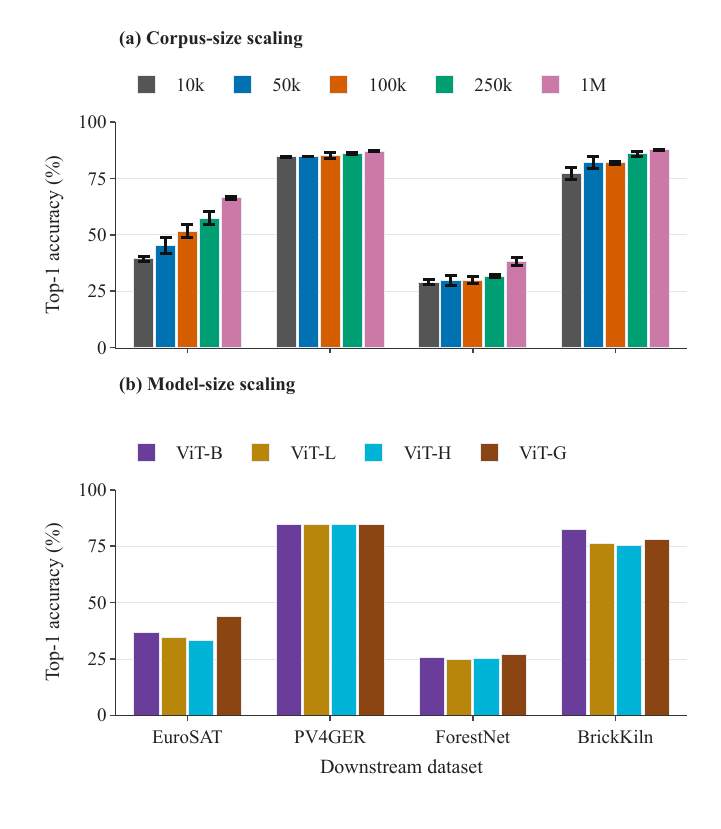}
  \caption{Classification transfer across the four evaluated GEO-Bench datasets: (a) corpus-size scaling; (b) model-size scaling.
    Corpus bars show five-seed means and sample SD after five epochs; model bars use seed 42.
  Frozen-feature accuracy uses $k=200$.}
  \label{fig:scaling_classification}
\end{figure}

\begin{figure}[p]
  \centering
  \includegraphics[width=\linewidth]{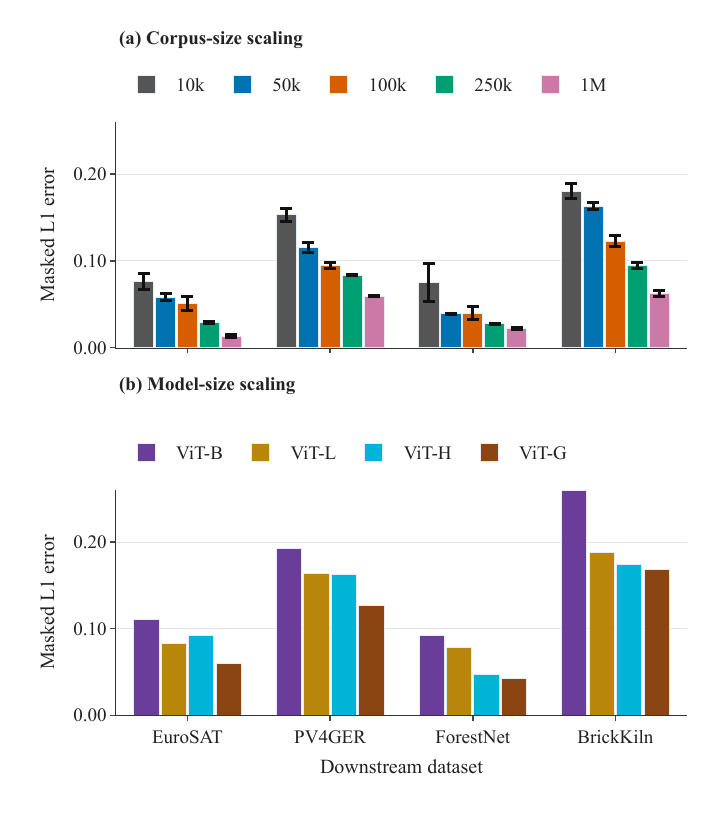}
  \caption{Benchmark reconstruction diagnostics: (a) corpus-size scaling; (b) model-size scaling.
    The image populations are EuroSAT, PV4GER, ForestNet, and BrickKiln.
    Corpus bars show means and sample SD over five pretraining seeds; model bars use seed 42.}
  \label{fig:scaling_reconstruction}
\end{figure}

\begin{figure}[p]
  \centering
  \includegraphics[width=\linewidth]{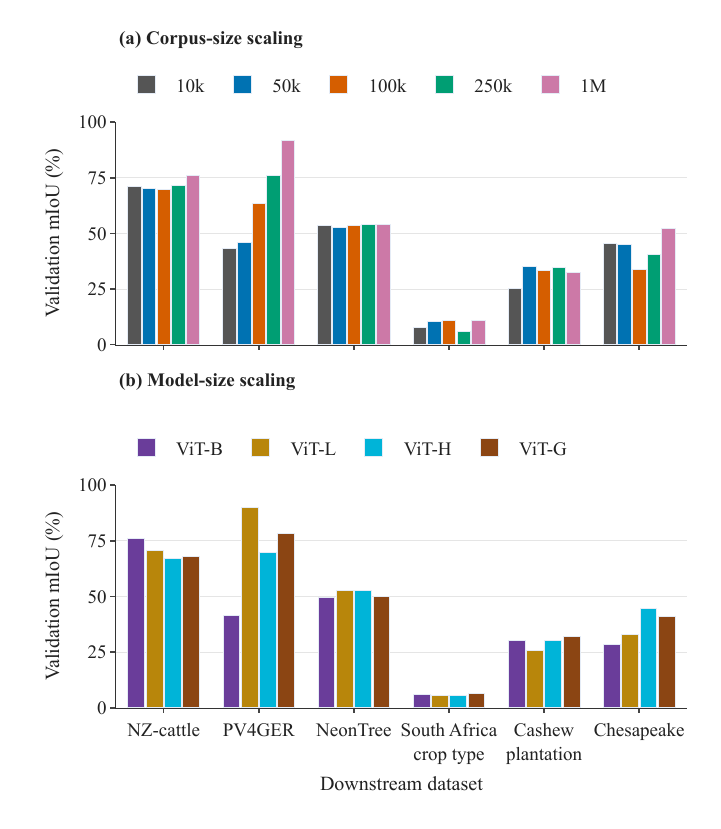}
  \caption{Validation segmentation across all six evaluated datasets: (a) corpus-size scaling; (b) model-size scaling.
    PV4GER denotes the segmentation task in this figure.
    All bars use pretraining seed 42 and report validation mIoU.
  Corpus runs use five epochs. Model runs use capacity-dependent token budgets and the reported checkpoints for each task.}
  \label{fig:scaling_segmentation}
\end{figure}

Figures~\ref{fig:scaling_classification}, \ref{fig:scaling_reconstruction}, and~\ref{fig:scaling_segmentation} pair the corpus-size and model-size studies for each evaluation type.
The corpus classification means for ForestNet, BrickKiln, and PV4GER change from 29.12\%, 77.20\%, and 84.66\% to 38.10\%, 87.73\%, and 87.15\%, respectively.
Beyond the examples in Section~\ref{sec:scaling-results}, NZ-cattle mIoU changes from 71.28\% to 76.14\%, Chesapeake from 45.60\% to 52.29\%, cashew plantation from 25.36\% to 32.66\%, and South Africa crop type from 7.71\% to 11.13\%, with an intermediate minimum of 5.89\% for the latter.

For model-size scaling, ForestNet accuracy changes from 25.58\% for ViT-B to 26.79\% for ViT-G, while PV4GER is 84.68\% for both.
The intermediate ViT-L and ViT-H detection endpoints are both below ViT-B, at reported AP50 values of 12.90\% and 11.50\%.
The highest observed segmentation endpoints differ: ViT-B leads NZ-cattle (75.97\% mIoU), ViT-L leads PV4GER (89.87\%) and NeonTree (52.85\%), ViT-H leads Chesapeake (44.51\%), and ViT-G leads cashew plantation (31.87\%) and South Africa crop type (6.28\%).
These rankings describe the results for a single pretraining seed.

Benchmark reconstruction is a separate diagnostic from held-out pretraining validation loss and downstream transfer.
ViT-G has the lowest observed masked-L1 error on all four benchmark image populations; EuroSAT decreases from 0.1102 for ViT-B to 0.0593 for ViT-G and ForestNet from 0.0927 to 0.0423.

% !TeX root = ../main.tex
\section{Dataset-mixing details}
\label{app:mixing-details}
This appendix documents source-selection probabilities, the selected campaign allocation, and the scored source inventories used to interpret the mixture results.

\subsection{Source allocation and comparable cohorts}
\label{app:mixture-screens}
The three main-text mixtures share 5,000 updates, per-device batch 40, accumulation three, one node and a periodic learning-rate schedule with period 100 updates.
Other source screens use different accumulation or schedule periods and are not pooled with this cohort.
The matched cohort's intended source probabilities are listed in Table~\ref{tab:exploratory_mix_weights}.

\begin{table}[htbp]
  \centering\small
  \caption{Equal-weight allocations in the focused exploratory cohort.
  Entries are source-selection percentages.
  Full denotes fMoW-Full.}
  \label{tab:exploratory_mix_weights}
  \begin{tabular}{lrrrrr}
    \toprule
    Allocation & Akupara & PlanetEU & xView & RarePlanes & Full \\
    \midrule
    Two sources & 50.00 & 50.00 & 0.00 & 0.00 & 0.00 \\
    Four sources & 25.00 & 25.00 & 25.00 & 25.00 & 0.00 \\
    Five sources & 20.00 & 20.00 & 20.00 & 20.00 & 20.00 \\
    \bottomrule
  \end{tabular}
\end{table}

The hand-weighted source records assign Akupara/fMoW-Full/RarePlanes/xView percentages of 34/13/10/43 for the low-temperature allocation, 21/0.5/0.5/78 for the size-proportional allocation, and 65.5/6/10/18.5 for the target allocation.
We interpret each validation loss within its source-specific evaluation population.

\subsection{Campaign allocation designs}
The longer-campaign designs vary Akupara's share while retaining PlanetNK, PlanetEU, fMoW-RGB, xView, and RarePlanes (Table~\ref{tab:final_mixes}).
We selected Base for the ViT-L campaign as a practical balance between broad-scene imagery and exposure to temporal and curated sources.
Task-specific transfer results from the matched ViT-B mixtures informed that choice.

\begin{table}[htbp]
  \centering\small
  \caption{Source-selection probabilities for longer-campaign designs, in percent.
    Base is the selected allocation; Heavy and Light bracket its Akupara share.
    RP denotes RarePlanes and fMoW denotes fMoW-RGB.
    These designs use ViT-L. The matched ViT-B mixtures use fMoW-Full.}
  \label{tab:final_mixes}
  \begin{tabular*}{\linewidth}{@{\extracolsep{\fill}}lrrrrrr@{}}
    \toprule
    Mix & Akupara & PlanetNK & PlanetEU & fMoW & xView & RP \\
    \midrule
    Heavy & 75.00 & 9.00 & 9.00 & 5.00 & 1.50 & 0.50 \\
    Base & 60.00 & 12.00 & 12.00 & 10.00 & 4.00 & 2.00 \\
    Light & 45.00 & 15.00 & 15.00 & 15.00 & 6.00 & 4.00 \\
    \bottomrule
  \end{tabular*}
\end{table}

\subsection{Source-score inventory}
\label{app:source-score-inventory}
Table~\ref{tab:source_score_cohorts} maps the scored base-valid chip populations to the available inventories and configured training manifests described in Section~\ref{sec:pretraining-datasets}.
The counts describe the stored chip inventory before strict-collar filtering. Figure~\ref{fig:source_interest_distributions} shows the score distributions for these inventories.

\begin{table}[htbp]
  \centering\small
  \caption{Scored base-valid $448$-pixel chip cohorts.
    PlanetNK statistics use the available scored sample; image counts identify the scored and configured inventories.
  RGB includes RGB/MSRGB presentations. Table~\ref{tab:datasets} lists the available source inventory sizes.}
  \label{tab:source_score_cohorts}
  \setlength{\tabcolsep}{6pt}
  \begin{tabular}{lrr}
    \toprule
    Source & Scored chips & Mean interest \\
    \midrule
    Akupara & 4,265,874,281 & 0.03965 \\
    xView & 35,282 & 0.05875 \\
    RarePlanes & 4,193 & 0.03904 \\
    fMoW-Full & 110,005 & 0.02113 \\
    fMoW-RGB & 3,131,023 & 0.14024 \\
    PlanetEU (6,152/6,152 images) & 1,997,249 & 0.01444 \\
    PlanetNK (28,288/29,454 images) & 9,054,249 & 0.02127 \\
    \bottomrule
  \end{tabular}
\end{table}

\subsection{Structural interest under source allocations}
\label{app:mixture-interest}
Figure~\ref{fig:mixture_interest_transfer} places the matched two-, four-, and five-source classification endpoints against the corresponding nominal means, retaining the same three conditions per task.
We calculate each nominal mean from the source means and configured draw probabilities using Eq.~\eqref{eq:mixture_interest_summary}.

The candidate Heavy, Base, and Light allocations have nominal means of 0.04104, 0.04523, and 0.04932, respectively.
The separate low-temperature, size-proportional, and target allocations have nominal means of 0.04540, 0.05445, and 0.04201; the Planet-only 40\% EU/60\% NK allocation has mean 0.01854.

% !TeX root = ../main.tex
\section{Interest-guided sampling: construction, protocols, and efficiency}
\label{app:interest-details}
This appendix first documents sidecar construction and illustrates the resulting structural features and chip scores.
It then describes offline planning and experimental comparisons, downstream content-score diagnostics, and resource accounting.

\subsection{Sidecar construction and storage}
\label{app:interest-generation}
\subsubsection{Radiometric scaling}
\label{app:source-scaling}
Raw pixel values are normalized per band as
\begin{equation}
  X_b(p) = \operatorname{clip}\!\left(
    \frac{I_b(p)-m_0}{d_b}, 0, 1
  \right),
  \label{eq:source_scaling}
\end{equation}
where $I_b(p)$ denotes the raw value, $m_0$ is the offset (defaulting to zero), and $d_b>0$ is the scaling divisor determined from source metadata or encoding ranges.

\subsubsection{Feature definitions}
\label{app:structural-feature-definitions}
Before feature extraction, invalid pixels in each band are replaced with the mean of source-valid scaled pixels within the processing region (scene or tile), or zero if no valid pixels exist.
This filling reduces artificial contrast but does not affect chip eligibility.
Let $\widetilde X_b$ denote the filled band and $P$ the mean across the $C$ selected bands.

We define $\mu_w[F](p)$ as the local mean of $F$ over a square neighborhood of width $w$ centered at pixel $p$, using edge-replicated padding.
Texture and gradient features use $w\in\{15,31,63\}$ pixels; the remaining features use $w=15$.
All window widths are in pixels.

\begin{enumerate}
  \item \textbf{Local intensity variation.}
    Measures local texture using the standard deviation:
    \begin{equation}
      F_{\mathrm{std},w}(p) =
      \sqrt{\max\!\left(
          \mu_w[P^2](p)-\mu_w[P](p)^2,0
      \right)+\varepsilon_f},
      \label{eq:local_std}
    \end{equation}
    where $\varepsilon_f=10^{-6}$ provides numerical stability.

  \item \textbf{Gradient magnitude.}
    Captures first-order structure using unnormalized $3\times3$ Sobel kernels $K_x$ and $K_y$:
    \begin{equation}
      F_{\mathrm{grad},w}(p) =
      \mu_w\!\left[
        \sqrt{(K_x\star P)^2+(K_y\star P)^2+\varepsilon_f}
      \right](p),
      \label{eq:gradient_feature}
    \end{equation}
    where $\star$ denotes cross-correlation.

  \item \textbf{Laplacian magnitude.}
    Captures second-order structure using the four-neighbor Laplacian kernel $K_L$:
    \begin{equation}
      F_{\mathrm{lap},15}(p) =
      \mu_{15}[|K_L\star P|](p),
      \label{eq:laplacian_feature}
    \end{equation}
    where $K_L$ has center coefficient $-4$ and unit coefficients at its four adjacent pixels.

  \item \textbf{Band disagreement.}
    Measures cross-band variation using the population standard deviation across selected bands:
    \begin{equation}
      F_{\mathrm{band}}(p) =
      \mu_{15}\!\left[
        \sqrt{\frac{1}{C}\sum_{b=1}^{C}
        (\widetilde X_b-P)^2}
      \right](p).
      \label{eq:band_feature}
    \end{equation}
    This feature is zero for single-band imagery and depends on channel selection and scaling.
\end{enumerate}

\subsubsection{Channel normalization and fusion defaults}
\label{app:feature-normalization}
The eight pooled feature channels use the fixed amplitude scales and fusion weights in Table~\ref{tab:feature_fusion}.
Pooling and fusion follow Eqs.~\eqref{eq:feature_pooling} and~\eqref{eq:fused_score} in the main text.
\begin{table}[htbp]
  \centering\small
  \caption{Structural feature channels, normalization scales, and fusion weights.
  The 63-pixel gradient channel serves as a diagnostic and has zero fusion weight ($\alpha_k=0$).}
  \label{tab:feature_fusion}
  \begin{tabular}{lrrr}
    \toprule
    Feature & Window $w$ & Scale $a_k$ & Weight $\alpha_k$ \\
    \midrule
    Local standard deviation & 15 & 0.5 & 0.18 \\
    & 31 & 0.5 & 0.22 \\
    & 63 & 0.5 & 0.18 \\
    Gradient magnitude & 15 & $4\sqrt{2}$ & 0.14 \\
    & 31 & $4\sqrt{2}$ & 0.10 \\
    & 63 & $4\sqrt{2}$ & 0.00 \\
    Laplacian magnitude & 15 & 4.0 & 0.08 \\
    Band disagreement & 15 & 0.5 & 0.10 \\
    \bottomrule
  \end{tabular}
\end{table}

\subsubsection{Filter boundaries and tiled support}
\label{app:filter-support}
The unnormalized derivative kernels used in the feature definitions above are
\begin{equation}
  K_x=
  \begin{bmatrix}1&0&-1\\2&0&-2\\1&0&-1
  \end{bmatrix},\qquad
  K_y=
  \begin{bmatrix}1&2&1\\0&0&0\\-1&-2&-1
  \end{bmatrix}.
  \label{eq:sobel_kernels}
\end{equation}
The Laplacian kernel has rows $(0,1,0)$, $(1,-4,1)$, and $(0,1,0)$.

Replicate padding is applied separately at each filter stage.
Local standard deviation pads the proxy before computing the mean and mean square.
Gradient magnitude first pads by one for Sobel cross-correlation, forms the stabilized magnitude, then replicates that magnitude before neighborhood averaging.
Laplacian magnitude similarly pads before the derivative and again before averaging its absolute value.
Band disagreement forms population standard deviation across bands, then replicates before its 15-pixel average.
It is zero for one selected band.

For window widths $\mathcal W=\{15,31,63\}$, the default configured tile halo is
\begin{equation}
  h=\left\lfloor\frac{\max\mathcal W}{2}\right\rfloor+2.
  \label{eq:tile_halo}
\end{equation}
A neighborhood of width $w$ has radius $\lfloor w/2\rfloor$ and each derivative kernel adds one pixel of local support.
The configured extra two pixels provide margin; Eq.~\eqref{eq:tile_halo} is not a proof of minimum required padding.
Tiles read the union of their chips and the surrounding halo, clipped to source bounds, and pool only the requested windows.
Global source statistics determine band divisors, and collar connectivity is evaluated relative to the true scene boundary.

\subsubsection{Stored features and reproducibility}
Large scenes are processed in overlapping tiles with shared scene-level scaling to limit memory usage.
Only windows in each tile's central region contribute to the final score grid.
Feature and score arrays are stored in half precision.
The planner converts stored scores to float32 for ranking and sampling, so quantization has already occurred.
Selected bands, scaling rules, validity thresholds, score precision, and inventory identity must therefore accompany the plan.

\FloatBarrier

\subsection{MSI feature and chip examples}
\label{app:interest-examples}
Figure~\ref{fig:chip_eligibility} illustrates pixel masks and whole-chip filtering.
The following figures document the MSI example used to illustrate structural interest in Figure~\ref{fig:interest_overlay}.

\subsubsection{Input and selected bands}
\begin{figure}[!htbp]
  \centering
  \includegraphics[width=\linewidth]{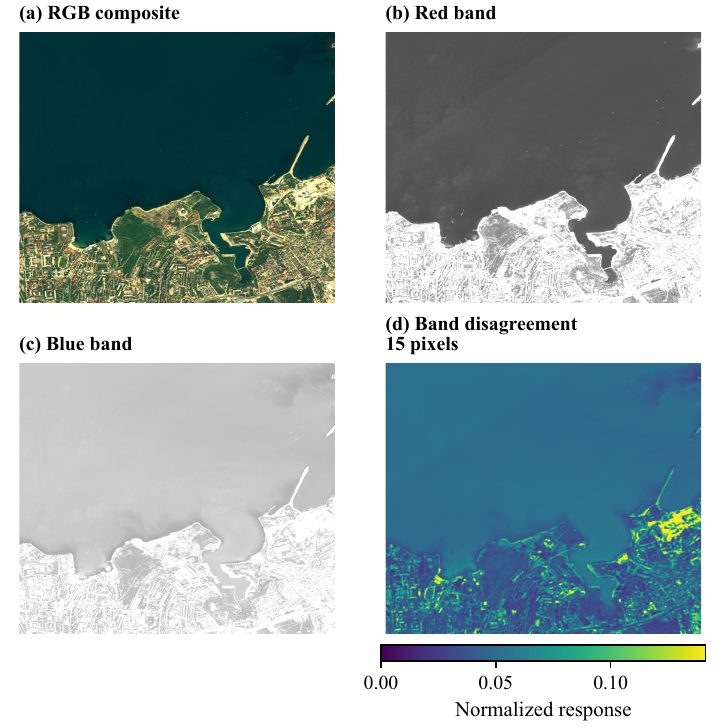}
  \caption{MSI inputs and band disagreement for the same crop as Figure~\ref{fig:interest_overlay}.
  (a) RGB composite from native bands 3, 2, and 1.
  (b,c) Red and blue bands, displayed with the same intensity limits.
  (d) The locally averaged population standard deviation across all three selected RGB bands, using a 15-pixel window and the absolute normalization cap.
  The displayed RGB and grayscale images use contrast stretching.}
  \label{fig:msi_band_detail}
  \Description{RGB composite, red band, blue band, and nonzero band-disagreement response for an MSI crop containing coastal urban areas and water.}
\end{figure}

The example is a four-band MSI scene acquired on 5 May 2021 (Akupara gid 489021).
Native bands 3, 2, and 1 supply red, green, and blue, respectively; all feature calculations use these three bands.
The input is scaled by 2,047, consistent with its recorded 11-bit encoding.
A common contrast stretch is applied only to the displayed imagery.
Figure~\ref{fig:msi_band_detail} shows the RGB input, individual red and blue responses, and the band-disagreement channel.
Differences between the selected bands produce nonzero disagreement even over spectrally colored but spatially smooth water.

The globally aligned example begins at native column 6,720 and row 4,928 and spans $3,136\times2,688$ pixels, giving 42 nonoverlapping 448-pixel chips.
A 33-pixel halo supplies genuine neighboring pixels during feature computation.
All 42 chips in this crop satisfy the validity checks.

\subsubsection{Dense feature responses}
Figure~\ref{fig:interest_channels} illustrates the features and kernels defined in Appendix~\ref{app:structural-feature-definitions}.
The displayed maps are downsampled and clipped at the 99.5th percentile within each feature family, with common color limits across widths for standard deviation and gradient magnitude. Chip scores use native 448-pixel pooling and absolute normalization.

\begin{figure}[htbp]
  \centering
  \includegraphics[width=\linewidth]{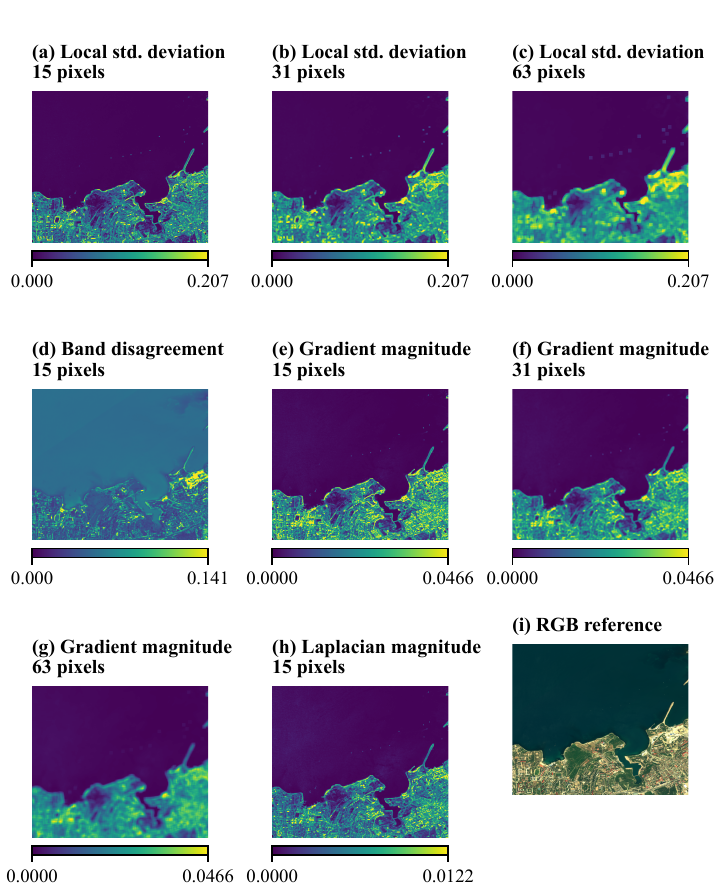}
  \caption{Dense structural features for the MSI crop in Figure~\ref{fig:interest_overlay}.
  Panels (a--c) show local standard deviation at widths 15, 31, and 63 pixels; (d) shows RGB band disagreement; (e--g) show gradient magnitude at the same three widths; and (h) shows 15-pixel Laplacian magnitude.
  Panel (i) provides the RGB reference.
  Features use absolute normalization; displayed color limits vary by family.
  Dense maps are reduced only for display.
  The 63-pixel gradient channel is diagnostic and has zero fusion weight.}
  \label{fig:interest_channels}
  \Description{Eight dense feature maps and an RGB reference show stronger local texture responses in built-up coastal areas than in smooth water, with nonzero RGB band disagreement.}
\end{figure}
\FloatBarrier

\subsubsection{Lowest- and highest-scoring chips}
\begin{figure}[htbp]
  \centering
  \includegraphics[width=\linewidth]{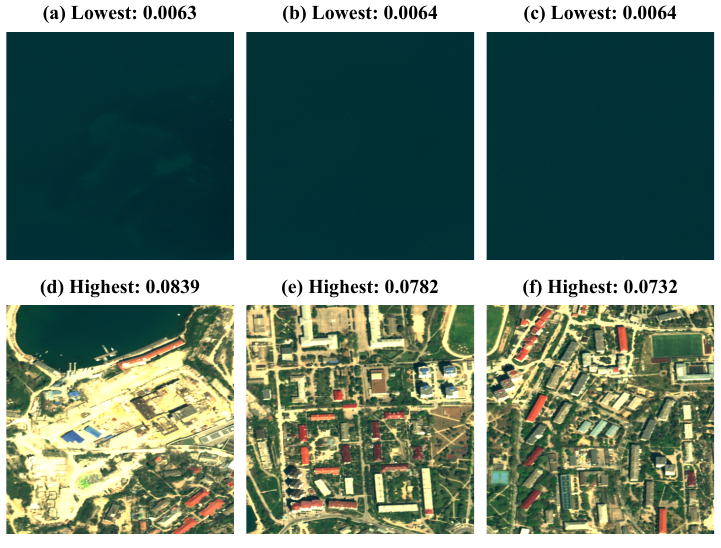}
  \caption{Three lowest-scoring chips (top) and three highest-scoring chips (bottom) from the MSI crop in Figure~\ref{fig:interest_overlay}.
  Each panel shows a complete native $448\times448$-pixel chip; titles give the fused score.
  Chips are selected using the unrounded scores and share a common RGB display stretch.
  Smooth-water examples receive lower scores than the illustrated built-up coastal chips.}
  \label{fig:interest_extremes}
  \Description{The three lowest-scoring chips show smooth water, and the three highest-scoring chips show built-up shoreline and urban detail.}
\end{figure}

Figure~\ref{fig:interest_extremes} shows the three lowest- and three highest-scoring chips among the 42 candidates, using their unrounded fused scores for selection.
The lowest scores, approximately 0.0063--0.0064, correspond visually to smooth water.
The highest scores, approximately 0.0732--0.0839, occur in chips containing built-up coastal structure.
Each panel shows a complete native 448-pixel chip with the same RGB display transform.
This comparison illustrates within-crop structural variation.

\FloatBarrier

\subsection{Offline planning and experimental protocol}
\label{app:interest-planning}
\subsubsection{Plan configuration}
The longer-campaign configuration generates 3,000 epoch plans using seed 42, a rank cutoff decreasing from 3,000 to one, score-weighted draws with exponent one, a probability floor of $10^{-4}$, and without-replacement history with reset on exhaustion.
Base-valid chips must have finite stored scores and zero stored border-collar fraction.

For each image, valid finite-score candidates are ranked by decreasing stored score, with grid row and column breaking ties.
Each accepted image contributes one target per planned epoch.
Selection and row shuffling use distinct deterministic random streams.
At exhaustion, a reset clears the retained image history before the next selection is marked used.
The plan stores image identifiers, grid indices, integer centers, scores, and collar fractions; its row count defines the epoch length.
The planner excludes images with no eligible chips.

\subsubsection{Resume and training integration}
The resume-capable generator reconstructs used-chip history by replaying prior selections and verifies existing epoch metadata before skipping completed files.
This requires unchanged inputs.
A plan audit checks epoch lengths, finite scores, collar thresholds, image membership, unique image rows, chip compatibility, and target bounds.

Training loads only the current epoch's plan, extracts targets in the scoring coordinate frame, and passes them through the Scale-MAE input pipeline.
Spatial locking disables subsequent target translation and scale changes; post-load flips, normalization, and model masking remain separate operations.
Measuring delivered exposure requires the actual training draws because distributed assignment and repeated source draws can change which planned targets reach the model.

\subsubsection{Coverage and plan diagnostics}
\label{app:interest-diagnostics}
Base-valid chips satisfy source-coverage thresholds.
Plan eligibility additionally requires finite stored scores and the configured collar threshold.
Pixel-area exclusions require aligned mask unions and intersections; chip fractions are not unique geographic area.
Exact-chip repetition, spatial overlap, and the fraction of the source dataset sampled are distinct quantities.
A control that samples uniformly from valid chips would help isolate the downstream effect of structural preference.

\subsubsection{Extended comparison and metric reconciliation}
\label{app:interest-comparison}
Table~\ref{tab:interest_endpoints} summarizes all seven downstream tasks at the shared reported 5,000-step checkpoint (250 completed epochs), using one ViT-B pretraining seed (42) per condition.
The trajectories remain in Figure~\ref{fig:interest_campaign_payoff}.
The common reported token convention assigns 60.216 million tokens per update, including one class token per chip.
We compare training exposure in optimizer updates. Estimating GPU-hour savings requires timing the runs and accounting for their GPU allocations.

\begin{table}[htbp]
  \centering\small
  \caption{Matched reported downstream endpoints for the extended campaign pair.
    Values are percentages; gains are percentage points, computed before display rounding.
  Classification uses $k=200$; detection retains the exported mAP label and segmentation reports validation mIoU.}
  \label{tab:interest_endpoints}
  \setlength{\tabcolsep}{6pt}
  \begin{tabular}{llrrr}
    \toprule
    Task & Metric & Conventional & Interest-guided & Gain \\
    \midrule
    EuroSAT & Accuracy & 55.22 & 68.22 & 13.00 \\
    PV4GER & Accuracy & 85.69 & 86.39 & 0.70 \\
    ForestNet & Accuracy & 28.82 & 34.58 & 5.76 \\
    BrickKiln & Accuracy & 81.38 & 89.59 & 8.21 \\
    DIOR-R & Reported mAP & 19.66 & 31.16 & 11.50 \\
    NZ-cattle & Validation mIoU & 68.70 & 74.68 & 5.98 \\
    PV4GER-seg & Validation mIoU & 68.56 & 76.96 & 8.40 \\
    \bottomrule
  \end{tabular}
\end{table}

\FloatBarrier

\subsection{Content-score diagnostics}
\label{app:content-diagnostics}
\subsubsection{Downstream validation interest inventory}
\label{app:downstream-interest-distributions}
\begin{figure}[p]
  \centering
  \includegraphics[width=\textwidth]{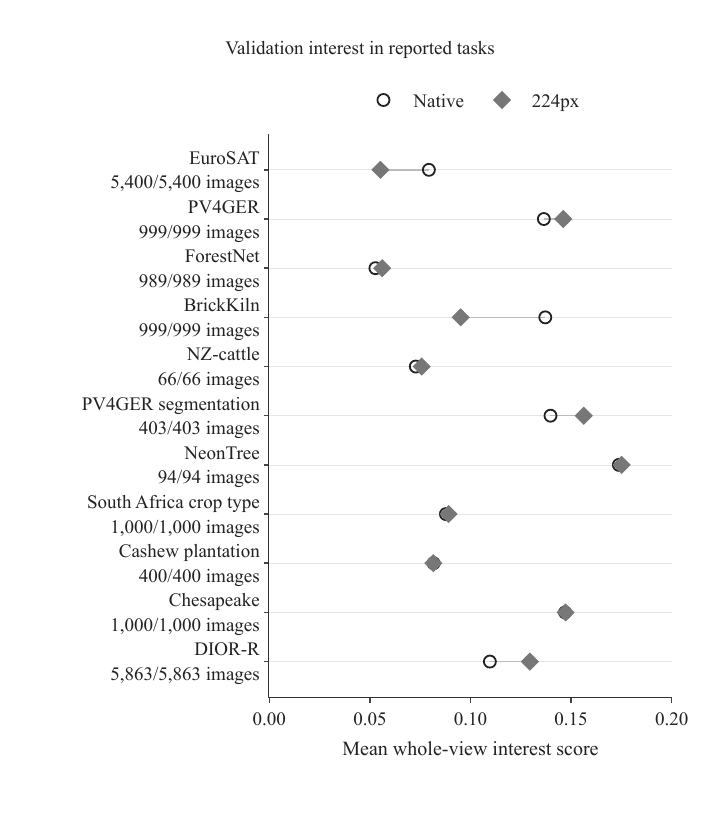}
  \caption{Mean whole-view structural interest for the 11 downstream task image populations used in the reported performance comparisons, scored at native resolution and after resizing to $224\times224$ pixels.
    Gray connectors link the separately calculated native and resized means for each dataset.}
  \label{fig:downstream_interest_means}
\end{figure}

\begin{figure}[p]
  \centering
  \includegraphics[width=\textwidth]{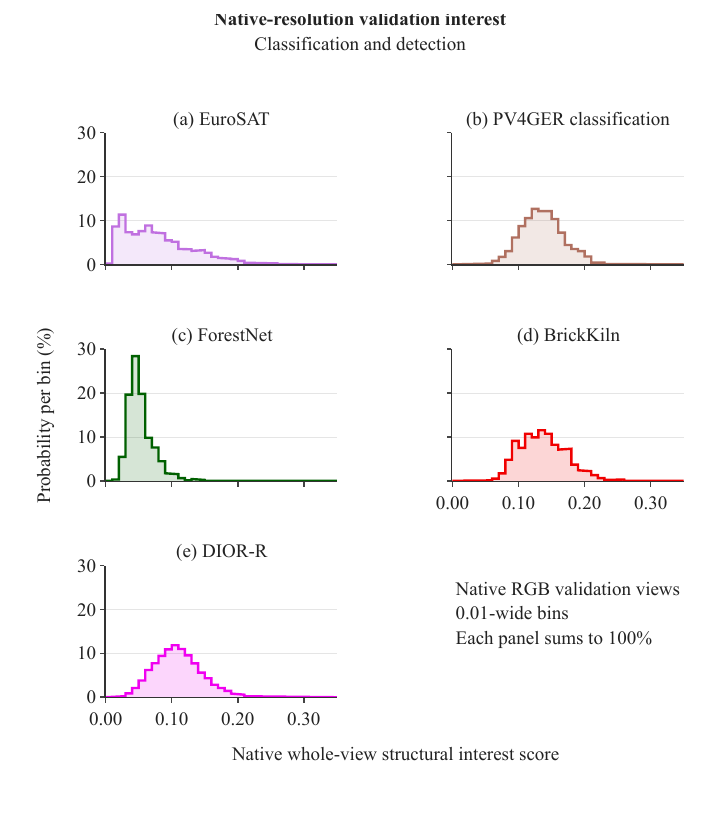}
  \caption{Native-resolution validation-image interest distributions for the four classification datasets and DIOR-R detection imagery.
    Common 0.01-wide bins span 0--0.35, and all panels share a 0--30\% probability-per-bin axis, also used in Figure~\ref{fig:downstream_interest_native_segmentation}.
    Each dataset is normalized independently to 100\%, with matching translucent fills at opacity 0.16.
    Scoring covers each validation inventory and includes whole-image RGB views with at least 95\% valid pixels.}
  \label{fig:downstream_interest_native_classification_detection}
\end{figure}

\begin{figure}[p]
  \centering
  \includegraphics[width=\textwidth]{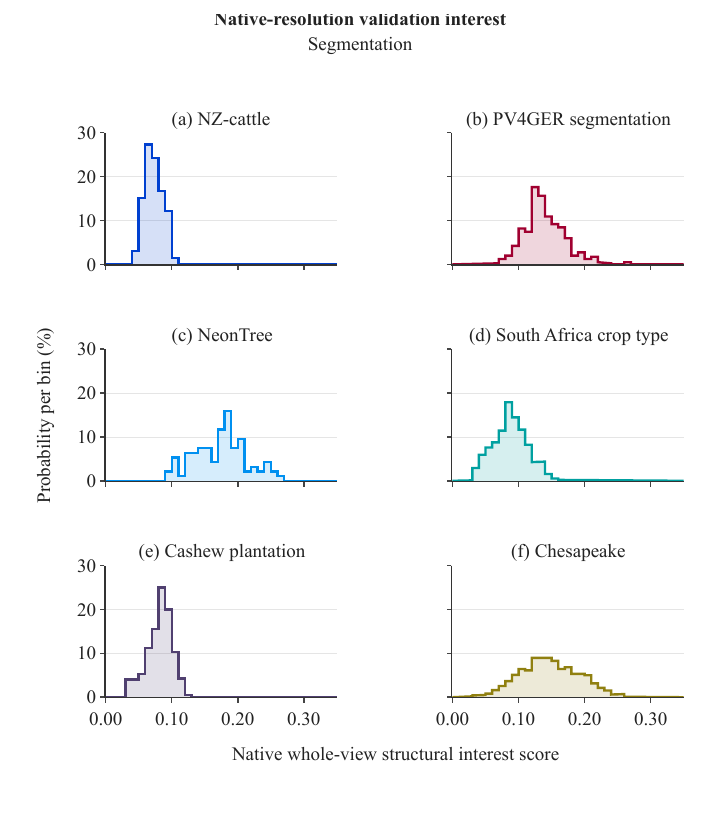}
  \caption{Native-resolution validation-image interest distributions for the six segmentation datasets.
    PV4GER denotes the segmentation task here.
    Common 0.01-wide bins over 0--0.35, the shared 0--30\% probability-per-bin axis, independent normalization to 100\%, and opacity-0.16 fills match Figure~\ref{fig:downstream_interest_native_classification_detection}.
    Scoring covers each validation inventory and includes native RGB views with at least 95\% valid pixels.}
  \label{fig:downstream_interest_native_segmentation}
\end{figure}

The content diagnostics cover the 11 datasets used in this paper's performance comparisons.
Figure~\ref{fig:downstream_interest_means} reports the native and standardized 224-pixel whole-view means and their processing coverage.
Figures~\ref{fig:downstream_interest_native_classification_detection} and~\ref{fig:downstream_interest_native_segmentation} show the underlying native-resolution distributions in separate dataset panels, using common axes and independently normalized percentages.
The scorer pools features over each decoded RGB image, using its known 8-bit encoding scale of 255, or over a bicubic square resize to $224\times224$ pixels.
Source-valid masks are constructed at native resolution and resized by nearest-neighbor interpolation for the standardized view; each view requires at least 95\% valid pixels.
Native and resized views retain separate eligibility counts and distributions.
Estimating the effect of resizing requires comparing both views on the same set of images.

\subsubsection{Downstream structural interest and classification transfer}
\label{app:interest-transfer-scores}
\begin{figure}[p]
  \centering
  \includegraphics[width=\textwidth]{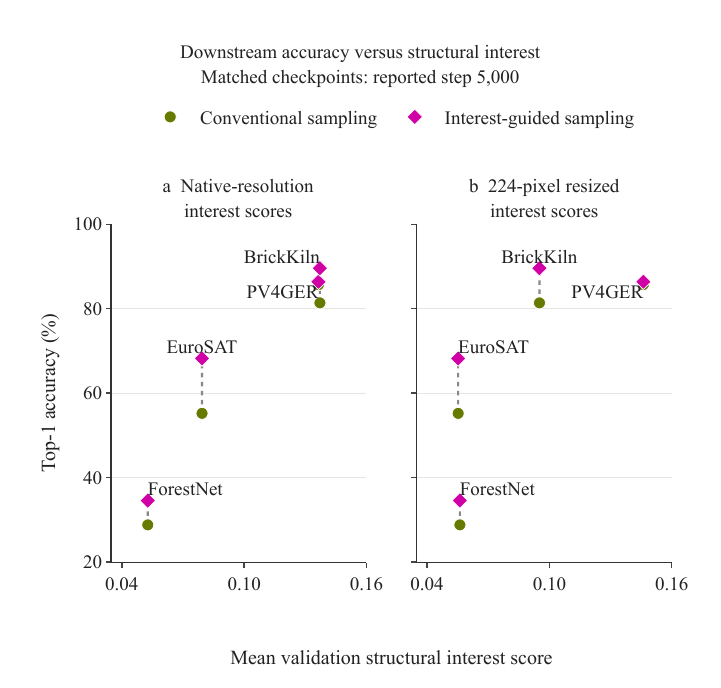}
  \caption{Classification accuracy versus mean validation structural interest for EuroSAT, PV4GER, ForestNet, and BrickKiln at the shared reported 5,000-step checkpoint (250 completed epochs), with one ViT-B pretraining seed (42) per sampling condition.
    Panels (a,b) repeat the same frozen-feature $k=200$ top-1 accuracies; only interest scoring changes from native-resolution images to images resized to $224\times224$ pixels.
  Olive circles show conventional sampling, and magenta diamonds show interest-guided sampling. A dotted connector joins the two accuracies for each dataset.}
  \label{fig:interest_transfer_accuracy}
\end{figure}

Figure~\ref{fig:interest_transfer_accuracy} relates the four classification endpoint pairs already reported in Section~\ref{sec:interest-results} to the complete downstream task interest inventories.
The cross-task diagnostic is descriptive, with four task pairs and one pretraining seed per sampling condition.
Both panels repeat the same $k=200$ accuracies; only the resolution used to compute the interest-score coordinate changes.
Each interest score pools features across the whole RGB image at native resolution or after bicubic resizing to $224\times224$ pixels.
Task difficulty and accuracy ceilings limit interpretation.

\FloatBarrier

\subsection{Exposure and efficiency metrics}
\label{app:interest-efficiency}
For 448-pixel chips and patch side length four, each input contains 12,544 patch positions.
We report these positions as input patch tokens; masking reduces the encoder's processed sequence, so this count is not a FLOP measurement.
The effective update batch is the per-device chip batch multiplied by the GPU count and gradient-accumulation factor.
For the intended ViT-L configuration, 32 chips on each of 120 GPUs without accumulation correspond to 3,840 chips and 48,168,960 input patch tokens per update.
At a fixed effective batch size, changing the GPU count can affect communication costs and throughput.

The motivating allocation provides 86,400 training GPU-hours over 30 days.
This is a planned resource budget.
Actual campaign costs comprise score generation, epoch planning, pretraining, and downstream evaluation, with CPU work and GPU allocations reported separately.
The estimate for processing all Akupara patch positions uses an empirically measured training throughput of $499.5$ million input patch tokens per hour across a 15-node DGX H100 setup.
This rate applies to pretraining on the measured configuration.

\subsubsection{Measured Akupara subset}
We benchmarked 64 full raster records selected from the orthorectified Akupara training manifest by pixel-count and declared asset-layout strata, using sampling seed 42.
The source inventory contains 944,133 records, of which 943,792 can contain a 448-pixel window; 341 undersized records are outside the benchmark's target population.
All 64 sampled records produced sidecars, including four with no valid candidates.
The remaining 60 provide 114,633 base-valid windows.
On one NVIDIA H100 80\,GB HBM3 GPU with four allocated CPU cores, generation required 1.490 allocated GPU-hours (Table~\ref{tab:akupara-subset-cost}).

\begin{table}[htbp]
  \centering\small
  \caption{Measured preprocessing for the 64-raster sample from Akupara.
  Windows and stride are 448 pixels.
  Automatic processing selected 28 tiled and 36 full-scene inputs; tiles cover $32\times32$ chip positions with a 33-pixel halo.
  Scaling is metadata/encoding-based and feature normalization is absolute.
  The RGB request repeats the sole band for panchromatic inputs; 21 sampled records follow that path.
  GPU memory and scheduler host RSS are sampled maxima; GNU time supplies a separate process host-RSS measurement.
  Compressed NPZ sidecar sizes are given in decimal GB and MB.}
  \label{tab:akupara-subset-cost}
  \begin{tabular}{lr}
    \toprule
    Measurement & Value \\
    \midrule
    Processed rasters / completed sidecars & 64 / 64 \\
    Records without valid candidates & 4 \\
    Base-valid windows & 114,633 \\
    Process elapsed time (h) & 1.488 \\
    Allocated GPU-hours & 1.490 \\
    Allocated CPU core-hours & 5.960 \\
    Per-image time median / p90 (s) & 16.76 / 290.81 \\
    Scheduler GPU memory (GiB) & 35.11 \\
    Scheduler host RSS (GiB) & 87.10 \\
    GNU-time host RSS (GiB) & 89.69 \\
    Encoded source-raster bytes (GB) & 176 \\
    NPZ sidecar bytes (MB) & 2.12 \\
    NPZ size median / p90 (bytes) & 12,103 / 97,329 \\
    NPZ/source storage ratio (\%) & 0.00120 \\
    \bottomrule
  \end{tabular}
\end{table}

The process elapsed interval is measured by GNU time; allocation includes the wrapper's additional work.
Per-image intervals include raster loading and sidecar writing.
Encoded source bytes count each of the 64 source files once and are not physical I/O traffic.
The NPZ files total 2,115,896 bytes; adjacent per-sidecar JSON metadata adds 28,318 bytes and is excluded from the reported NPZ ratio.
These figures cover sidecar generation and storage for the sampled rasters.

\subsubsection{Scope of efficiency claims}
A full-campaign comparison must include score generation, border repair, epoch planning, pretraining, and downstream evaluation, with elapsed time, GPU-hours, and CPU core-hours accounted for separately.
Throughput counts unique successful asset/sidecar pairs per stated elapsed interval; retries add cost without increasing that numerator, and pairs equal scenes only for one asset per scene.
Encoded-source byte throughput is distinct from physical I/O, and storage ratios use the matching unique source-byte total.
The one-time sidecar generation cost can be amortized across the $K$ campaigns that reuse the same sidecars.

% !TeX root = ../main.tex
\section{Downstream evaluation details}
\label{app:downstream-evaluation}
The reported performance comparisons cover EuroSAT, PV4GER, ForestNet, and BrickKiln classification, DIOR-R oriented detection, and the six segmentation tasks.
Separate image-content diagnostics for these datasets appear in Appendix~\ref{app:downstream-interest-distributions}.

\subsection{Downstream evaluation protocols}
\label{app:downstream-details}
Evaluations follow the companion framework~\cite{evaluationframework}, with the pretrained backbone frozen throughout task-specific adaptation.
We retain the feature extraction, input geometry, adaptation budgets, and metric conventions needed to interpret the comparisons; inherited decoder architecture and optimization details follow that reference.

\subsubsection{Nearest-neighbor classification}
The frozen encoder supplies the class-token representation, with reference features and labels from the GEO-Bench training split and queries from its validation split.
Images are resized to $224\times224$ pixels and normalized with three-channel mean and standard deviation $(0.5,0.5,0.5)$.
Features are L2-normalized; cosine-similarity neighbors vote with softmax-normalized, temperature-scaled weights at temperature 0.07.
The reported metric is top-1 accuracy at $k=200$.

\subsubsection{Semantic segmentation}
A trainable Dense Prediction Transformer (DPT) decoder adapts features from four depth-dependent layers of the frozen encoder using the companion configuration~\cite{evaluationframework}.
Decoder training uses $224\times224$-pixel inputs for 40,000 iterations.
Validation runs every 1,000 iterations and reports mean intersection-over-union (mIoU), using 224-pixel sliding windows with stride 112.
Validation mIoU tracks segmentation transfer across pretraining checkpoints.

\subsubsection{Oriented object detection}
DIOR-R evaluation uses Faster R-CNN with oriented bounding-box components, implemented with MMDetection and MMRotate.
Four intermediate transformer representations are adapted to strides 4, 8, 16, and 32 and passed to a feature pyramid.
Table~\ref{tab:detection_layers} records the depth-dependent extraction layers used in the backbone-size comparison.
Only the task-specific adaptation components are trained, using the companion configuration for 12 epochs on images resized to fit within $448\times448$ pixels while preserving aspect ratio.

\begin{table}[htbp]
  \centering\small
  \caption{Transformer layers used for detection feature extraction, following the companion evaluation protocol~\cite{evaluationframework}.
  Indices are zero-based; these choices preserve the depth-dependent feature extraction used in the reported backbone comparisons.}
  \label{tab:detection_layers}
  \begin{tabular}{rc}
    \toprule
    Encoder depth & Selected layer indices \\
    \midrule
    12 & $(5,7,9,11)$ \\
    24 & $(7,11,15,23)$ \\
    32 & $(11,15,23,31)$ \\
    48 & $(19,27,35,47)$ \\
    \bottomrule
  \end{tabular}
\end{table}

Scaling results retain the supplied AP50 label, with fractional values converted to percentages for display.
The extended interest-guided comparison reports DIOR-R mAP.

\subsubsection{Benchmark reconstruction}
The quantitative benchmark diagnostics in Figure~\ref{fig:scaling_reconstruction} use the checkpoint's existing Scale-MAE decoder on the four classification image populations, without fitting a separate reconstruction head.
Masked L1 denotes absolute reconstruction error under the checkpoint's saved masking and normalization settings.
Each reconstruction diagnostic uses a small sample from the corresponding benchmark.

\end{document}